\documentclass{article}

\usepackage{graphicx}
\usepackage{subfigure}
\usepackage{booktabs}
\usepackage{hyperref}

\usepackage[preprint]{icml2027}

\usepackage{algorithm}
\usepackage{algorithmic}

\newcommand{\Require}{\REQUIRE}
\newcommand{\Ensure}{\ENSURE}
\newcommand{\State}{\STATE}
\newcommand{\For}{\FOR}
\newcommand{\EndFor}{\ENDFOR}
\newcommand{\If}{\IF}
\newcommand{\Else}{\ELSE}

\newcommand{\EndIf}{\ENDIF}

\newcommand{\Call}[2]{\ensuremath{\mathrm{#1}(#2)}}

\usepackage{amsmath}
\usepackage{amssymb}
\usepackage{mathtools}
\usepackage{amsthm}
\usepackage{multirow}
\usepackage[table]{xcolor}
\usepackage{xspace}
\usepackage{tabularx}
\usepackage{makecell}
\usepackage{array}
\usepackage{enumitem}
\usepackage{csquotes}
\usepackage{pifont}

\usepackage{placeins}
\usepackage{stfloats}

\icmltitlerunning{TopoLearner: Topological Continual Learning for Large Language Models}

\newcommand{\appendixplot}[3]{
    \begin{figure*}[!b]
        \centering
        \includegraphics[width=0.92\textwidth]{#1}
        \caption{#2}
        \label{#3}
    \end{figure*}
}

\newcommand{\best}[1]{{\bfseries \textcolor{blue}{#1}}}
\newcommand{\second}[1]{{\bfseries \textcolor{purple}{#1}}}

\newcommand{\ie}{{\it i.e.,~}}

\newcommand{\xhdr}[1]{\par\smallskip\noindent{\bfseries #1.}\hspace{0.5em}}

\newcommand{\K}{\mathcal{K}}

\newcommand{\W}{\mathcal{W}}
\newcommand{\X}{\mathcal{X}}

\newcommand{\PD}{\rm{PD}}

\newcommand{\method}{\textsc{TopoLearner}\xspace}
\newcommand{\graycell}[1]{\textcolor{black!60}{#1}}

\newcommand{\topol}[1]{\textsc{TopoL#1}\xspace}

\theoremstyle{plain}
\newtheorem{theorem}{Theorem}
\newtheorem{proposition}[theorem]{Proposition}

\newtheorem{corollary}[theorem]{Corollary}

\theoremstyle{definition}
\newtheorem{definition}[theorem]{Definition}

\theoremstyle{remark}

\begin{document}

\twocolumn[
\icmltitle{TopoLearner: Topological Continual Learning for Large Language Models}

\begin{icmlauthorlist}
    \icmlauthor{Abdulkadir Erol}{ucfcs}
    \icmlauthor{Tran Gia Bao Ngo}{ind}
    \icmlauthor{Santu Karmaker}{ucfcs}
    \icmlauthor{Cuneyt G. Akcora}{ucffin}
    \icmlauthor{Mubarak Shah}{ucfcs}
\end{icmlauthorlist}

\icmlaffiliation{ucfcs}{Department of Computer Science, University of Central Florida}
\icmlaffiliation{ind}{Independent Researcher}
\icmlaffiliation{ucffin}{Department of Finance, University of Central Florida}

\icmlcorrespondingauthor{Abdulkadir Erol}{abdulkadir.erol@ucf.edu}

\icmlkeywords{Continual Learning, Large Language Models, Topological Data Analysis, Parameter-Efficient Fine-Tuning}

\vskip 0.3in
]

\printAffiliationsAndNotice{}

\begin{abstract}
Continual fine-tuning requires large language models to acquire new tasks while limiting catastrophic forgetting and training cost. Existing parameter-efficient methods reduce the number of trainable parameters but do not identify which pretrained components should remain stable across tasks. We introduce \method, a topology-guided continual learning framework that measures structural changes in attention projection matrices and uses them to guide sequential adaptation. \method represents each projection matrix through its row vectors, summarizes their geometry using persistent homology, and compares successive model states using Wasserstein distance. The resulting task-induced topological profile ranks structurally sensitive projections for selective freezing. We develop policies that reuse, replace, smooth, or conditionally refresh this profile throughout a task sequence. On the standard continual learning benchmark, \method achieves an average accuracy of 80.2\%, improving over sequential full fine-tuning and sequential LoRA by 5.3 and 5.0 percentage points, respectively. On the large number of tasks benchmark, it achieves 72.0\% average accuracy, exceeding the same baselines by 2.2 and 9.1 points. Among the evaluated parameter-efficient methods, \method achieves the highest average accuracy on both benchmarks. Relative to sequential LoRA, the strongest parameter-efficient baseline, \method reduces total adaptation time, including topological profiling, by 41--58\% and changes only 9.1\% of the pretrained parameters, 49\% fewer than sequential LoRA. These results establish topology as a practical source of model-specific guidance for accurate and efficient continual adaptation.

\end{abstract}

\section{Introduction}

Large language models are increasingly adapted through sequences of tasks, domains, and data distributions. Sequential fine-tuning gives each task access to the full pretrained model, but repeated updates can overwrite earlier knowledge, distort pretrained features, and incur substantial training cost~\cite{mccloskey1989catastrophic, shi2024continual}. Parameter-efficient methods such as LoRA reduce the number of trainable parameters through low-rank updates~\cite{hu2022lora}. Continual-learning methods further constrain gradient directions, parameter subspaces, or update magnitudes to reduce interference across tasks~\cite{wang2023orthogonal,wang2025continual,du2024unlocking}. These methods control the size or algebraic form of an update. However, they do not directly identify which pretrained matrices undergo the largest structural reorganization and which matrices should remain stable as new tasks arrive.
\begin{figure*}[t]
\centering
\includegraphics[width=0.95\textwidth]{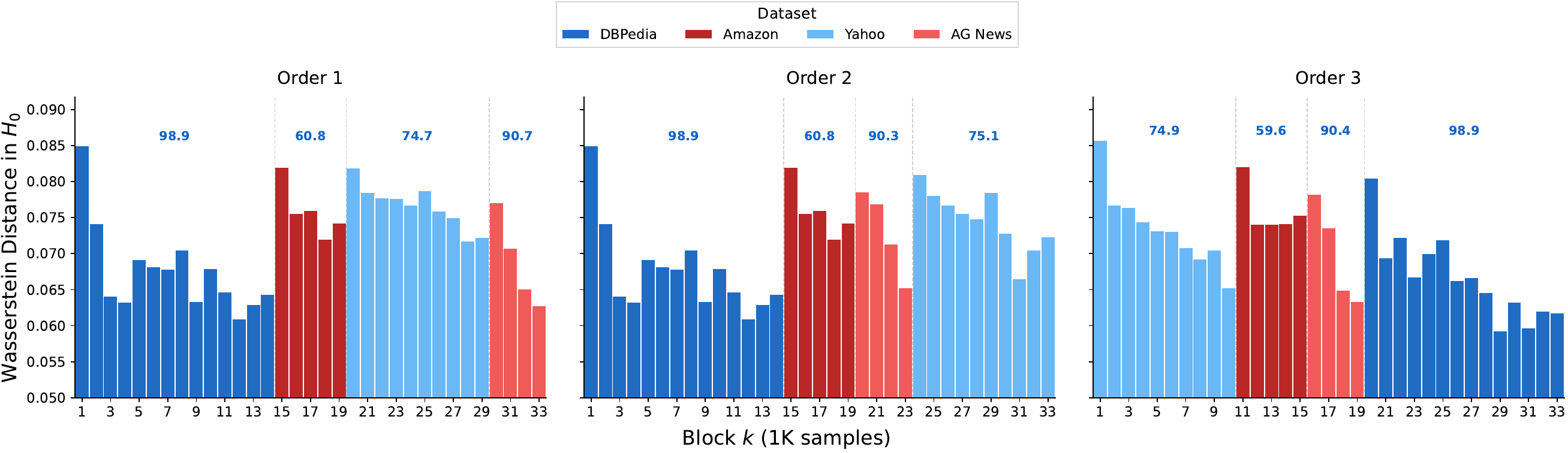}
\caption{Block-level Wasserstein analysis across three task orders. Each dataset is split into 1K-example blocks, and the $H_0$ Wasserstein distance is computed after each block-level fine-tuning update. Bar colors indicate the dataset, while blue text labels show the accuracy after fine-tuning (Learn).
}
\label{fig:block-wasserstein}
\vspace{-10px}
\end{figure*}
We study this problem through the geometry of attention projection matrices. For a linear projection $y=Wx$, each row of $W$ defines one output direction. The pairwise relations among these rows determine how aligned, redundant, or distinct the output channels are. Fine-tuning can preserve the overall norm of a matrix while changing these relations substantially. Entrywise update magnitudes therefore provide an incomplete account of how the matrix has reorganized. A matrix-level descriptor should summarize the relations among all rows, remain stable under small perturbations, and avoid a task-specific clustering threshold.

Persistent homology (PH) provides such a descriptor~\cite{carlsson2009topology,chazal2021introduction}. We represent the rows of each attention projection matrix as a point cloud under cosine distance and compute its persistence diagram, which records the scales at which output directions merge into connected groups. PH therefore gives a threshold-free summary of multiscale row connectivity. Through the PH lens, continual learning can be visualized as in Figure~\ref{fig:block-wasserstein}, where the effect of task order becomes directly observable.


We introduce \method, a topology-guided framework for continual fine-tuning. \method learns a topological profile from the structural changes induced by a task, ranks layers within each attention projection type by task-relative change, and freezes a small number of the highest-change matrices during the next task. This constrains the strongest task-specific departures and directs adaptation through the remaining projections. Our main configuration freezes the top three layers for each selected projection type; this budget is fixed across task orders and supported by a sensitivity analysis showing stable accuracy across small freezing budgets.

A continual-learning sequence can change which matrices are most sensitive. \method therefore includes four policies for maintaining the active profile. \topol{1} retains the profile learned from the first task. \topol{2} recomputes the profile after every task. \topol{3} smooths successive profiles through an exponential moving average. \topol{4} recomputes the profile only when measured forgetting exceeds a threshold. These policies separate four practical questions: whether an initial profile remains useful, whether recent tasks should replace earlier structural information, whether past profiles should persist, and whether repeated topological computation is justified by the observed forgetting.

We evaluate \method on the Standard Continual Learning benchmark and the Large Number of Tasks benchmark using \texttt{T5-Large}~\cite{raffel2020exploring}, with an additional evaluation on \texttt{Llama-3.2-3B}~\cite{grattafiori2024llama, meta2024llama32}. On the Standard Continual Learning benchmark, \topol{2} achieves an average final accuracy of $80.2\%$, compared with $74.9\%$ for sequential full fine-tuning and $75.2\%$ for sequential LoRA. On the Large Number of Tasks benchmark, it achieves $72.0\%$, compared with $69.8\%$ and $62.9\%$, respectively. \method also outperforms the other evaluated parameter-efficient continual-learning methods, including N-LoRA and GORP, on both benchmarks. Relative to sequential LoRA, the strongest parameter-efficient baseline in accuracy, \topol{2} reduces total adaptation time, including topological profiling, by $41$--$58\%$ and changes $49\%$ fewer pretrained parameters. Overall, it changes only $9.1\%$ of the pretrained parameters, which is $24\%$ lower than the next-lowest update rate among the evaluated baselines. Results on \texttt{Llama-3.2-3B} further show that the topology-based selection signal extends beyond encoder--decoder architectures.


This work makes three contributions. To the best of our knowledge, we are the first to use persistent homology of attention projection matrices for continual learning. We introduce task-relative topological distance, a matrix-level measure of changes in attention projection geometry, and use it to identify structurally sensitive projection matrices.

Second, we develop \method, a topology-guided continual learning framework that converts these distances into budgeted freezing profiles and maintains them through static, reset, moving average, or forgetting-triggered updates. Our theoretical analysis establishes the stability of the topological score under bounded perturbations of pairwise row relations and gives sufficient conditions for consistent freezing-profile selection across tasks.

Third, we evaluate \method on standard and long-sequence continual learning benchmarks with \texttt{T5-Large} and \texttt{Llama-3.2-3B}. \method improves final average accuracy over sequential full fine-tuning and sequential LoRA while changing only $9.1\%$ of pretrained parameters and reducing fine-tuning time. These results show that topology provides an effective and efficient model-specific signal for controlling where continual adaptation occurs.

\section{Related Work}

\xhdr{Topological analyses of language models}
~\citet{perez2021characterizing} represent a neural network as an abstract simplicial complex and construct a PH-based fingerprint for comparing trained models. ~\citet{purvine2023experimental} treat layer activations in convolutional neural networks as high-dimensional point clouds and use persistence-based distances to quantify differences between representation spaces.

Recent work has extended topological analysis to language models. ~\citet{fitz2024hidden} introduce perforation, a measure of topological complexity, and study the evolution of representation manifolds across model depth and training in autoregressive language models. ~\citet{gardinazzi2025persistent} use zigzag persistence to track topological features of prompt representations across transformer layers and derive a topology-based criterion for identifying redundant layers for pruning. ~\citet{fay2025shape} apply persistent homology to LLM activation point clouds under indirect prompt injection and backdoor fine-tuning, identifying a recurring signature of topological compression and changes in neuron-level information flow.

These methods study the topology of activations or representation spaces across layers, training stages, and input conditions. In contrast, we construct point clouds from the rows of attention projection weight matrices and measure their topological change across fine-tuning checkpoints. This change is used as a training-time control signal for matrix-level freezing in continual learning. To the best of our knowledge, prior work has not used persistent homology of LLM weight matrices to construct reusable freezing profiles for continual adaptation.

\xhdr{Continual Learning of LLMs} Continual learning aims to enable models to acquire new tasks while preserving previously learned knowledge. Existing approaches commonly rely on rehearsal, regularization, or architectural expansion. Rehearsal-based methods store and replay samples from previous tasks~\citep{lopez2017gradient,de2019episodic}, which may introduce storage and privacy concerns. Regularization-based methods penalize changes to parameters considered important for earlier tasks~\citep{kirkpatrick2017overcoming,farajtabar2020orthogonal}, while architecture-based methods isolate task-specific parameters or expand model capacity to reduce interference~\citep{razdaibiedina2023progressive}. However, these approaches may require access to previous data, additional task-specific parameters, or stored gradient information.

Recent work combines continual learning with parameter-efficient fine-tuning to reduce the computational cost of adapting LLMs.
N-LoRA introduces sparse updates to reduce parameter collisions across tasks~\citep{yang2025parameter}.
GORP jointly trains low-rank and full-rank parameters within a projected gradient space~\citep{wang2025continual}, and ELLA regularizes adapter subspaces to reduce interference while preserving useful knowledge transfer~\citep{dasbiswas2026ella}. These methods primarily control the direction, sparsity, or interaction of parameter updates. In contrast, we measure structural changes in attention projection matrices and use the resulting topological profiles to identify which pretrained components should remain stable during subsequent tasks. We further study how these profiles should be reused, updated, smoothed, or conditionally refreshed throughout a continual learning sequence.

\section{Preliminaries}

\xhdr{Topological tools} Persistent homology is a tool from topological data analysis that summarizes how topology evolves across a filtration~\citep{chazal2021introduction,hensel2021survey}. Let $\X=\{x_1,\dots,x_n\}\subset \mathbb{R}^{d}$ be a point cloud equipped with a distance function $\delta$. We construct the Vietoris--Rips filtration $\{\mathrm{VR}_\varepsilon(\X)\}_{\varepsilon \ge 0}$, where simplices are added according to pairwise distance at scale $\varepsilon$~\citep{chazal2021introduction}. For simplicity, we write this filtration as $\K_1 \subset \K_2 \subset \dots \subset \K_n$.

\xhdr{Topological features and persistence diagrams} For each complex $\K_i$ in the filtration, let $H_k(\K_i)$ denote its $k$th homology group, whose nontrivial classes represent $k$-dimensional topological features such as connected components for $k=0$, loops for $k=1$, and voids for $k=2$. As the filtration grows, features appear and disappear;  $q_j = ({b_j}, {d_j}) \in \PD(\X)$ represents the {birth} and  {death} times of a topological feature in $\X$ within a Persistence Diagram ($\PD$). The $k$th persistence diagram, denoted by $\mathrm{PD}_k(\X)$, is the multiset of  {birth}-{death} pairs for all such features. Features with larger persistence $d_j-b_j$ are often interpreted as more salient. 

\xhdr{$p$-Wasserstein distance} Given two persistence diagrams $\PD_k(\X)$ and $\PD_k(\X')$ in the same homological dimension $k$, their $p$-Wasserstein distance is
$\W{ass}_p(\PD_k(\X),\PD_k(\X')) = \min_{\phi}\left( \sum_j \|q_j-\phi(q_j)\|_\infty^p\right)^{1/p},$
where $\phi$ ranges over partial matchings with diagonal matching allowed. 
This distance measures how much the underlying topological summaries are different between two point clouds.

\xhdr{Task and fine-tuning} Let $f_\theta$ denote a pretrained large language model, parameterized by a collection of weight matrices $\theta = \{ W_i \}_{i=1}^{m}$, where $W_i \in \mathbb{R}^{n_i \times n_i'}$.

Given a downstream task $\mathcal{T}$ with training data $\mathcal{D}_{\mathcal{T}} = \{(x_r, y_r)\}_{r=1}^{N}$, fine-tuning solves $\tilde{\theta} =
\arg\min_{\vartheta}\frac{1}{N}\sum_{r=1}^{N}\ell\big(y_r,\ f_{\vartheta}(x_r)\big),$
where $\ell$ is a supervised loss function.  Fine-tuning updates the pretrained parameters $\theta$ to the new parameter set $\tilde{\theta}$.

\section{Topological Characterization of Continual Fine-Tuning}

Topological data analysis is based on the premise that the organization of data has meaningful structural properties \citep{carlsson2009topology}. In \method, we hypothesize that sequential fine-tuning changes the internal structure of a large language model through changes in its parameters and that the magnitude of this structural change differs across projection matrices. We therefore analyze each projection matrix before and after learning a continual learning task and use persistent homology to summarize its structural organization. The distance between the corresponding persistence diagrams provides a projection-level measure of topological change.

\method uses these changes to determine which projections should remain frozen and which should be updated for the next task. Projections with large topological changes are treated as more sensitive to continual adaptation, while projections with stable topology are preserved to retain previously learned knowledge. The objective is to improve continual learning by updating a small and structurally relevant subset of model parameters, reducing training cost and catastrophic forgetting while maintaining adaptation to new tasks.

Let $\{\mathcal{D}j\}_{j=1}^{T}$ be a sequence of continual-learning tasks (\ie datasets) with training order $\pi=(o_1,\ldots,o_T)$. Starting from the pretrained model $f_{\theta^{[0]}}$, the model is fine-tuned for $e$ epochs on $\mathcal{D}{o_1}$, and continues similarly through the remaining tasks. For each task position $r\in\{1,\ldots,T\}$, let $f_{\theta^{[r,e]}}$ denote the model after completing all epochs on $\mathcal{D}_{o_r}$.  As we focus on task-level changes in the model, we omit the epoch index $e$ to simplify notation. Thus, checkpoint $0$ is the pretrained model, and checkpoint $f_{\theta^{[r]}}$ is the model at the end of the $r$th continual-learning task.

During finetuning on $\mathcal{D}_{o_r}$, let $\theta^{[r]}$ denote the model parameters after all epochs (\ie $\theta^{[r]} = \theta^{[r,e]}$ ). The initial state of task $o_r$ is the terminal state of the preceding task: $\theta^{[r,0]}=\theta^{[r-1,e]}$, with $\theta^{[1,0]}=\theta^{[0]}$, and the final state after all datasets and epochs is $\theta^{[r]}$.

Let $\mathcal{L}=\{1,\ldots,L\}$ be the set of transformer layers and let $\mathcal{P}=\{q,k,v,\mathrm{out}\}$ be the set of projection types. For each layer $l\in\mathcal{L}$, projection type $\rho\in\mathcal{P}$, task position $r$, let $W_{l,\rho}^{[r]}$ denote the corresponding projection matrix. We index a projection by $i=(l,\rho)$ and let $\mathcal{I}\subseteq\mathcal{L}\times\mathcal{P}$ denote the collection of matrices considered for ranking and freezing.

\xhdr{Topological sensitivity pipeline}
For each matrix $W_i^{[r]}\in\mathbb{R}^{n_i\times n_i'}$, we form the row cloud $X_i^{[r]}=\{x_{i,1}^{[r]},\ldots,x_{i,n_i}^{[r]}\}\subset\mathbb{R}^{n_i'}$, where $x_{i,a}^{[r]}$ is the $a$th row of $W_i^{[r]}$. We use rows because they correspond to the output channels produced by the projection, which are the units whose relations we want to compare. Columns describe how one input coordinate contributes across all output channels and therefore define a different object. We equip each row cloud with a distance metric $\delta_i$, such as the cosine distance. For every threshold $\varepsilon\geq 0$, we construct a graph $\mathcal{G}_{\varepsilon}^{i,[r]}$ whose vertex set is $X_i^{[r]}$ and whose edges connect rows $a$ and $b$ whenever $\delta_i(x_{i,a}^{[r]},x_{i,b}^{[r]})\leq\varepsilon$. Promoting each clique in $\mathcal{G}_{\varepsilon}^{i,[r]}$ to a simplex gives the Vietoris--Rips complex $\mathrm{VR}_{\varepsilon}^{i,[r]}$~\citep{hensel2021survey}. The nested family $\{\mathrm{VR}_{\varepsilon}^{i,[r]}\}_{\varepsilon\geq 0}$ defines a filtration from which we compute the persistence diagram $\mathrm{PD}_k(X_i^{[r]})$ in homological dimension $k$.

\begin{definition}[Task-induced topological distance]
\label{def:task_relative_distance}
For a projection $i\in\mathcal{I}$ and task position $r\in \{1,\ldots,T\}$, we define the task-induced topological distance as the total topological change induced by task $\mathcal{D}_{o_r}$:
$TD_i^{[r]}:=Wass_p\left(\mathrm{PD}_k(X_i^{[r-1]}),\mathrm{PD}_k(X_i^{[r]})\right)$.
\end{definition}

\xhdr{Stability}
The task-relative topological distance $TD_i^{[r]}$ inherits the stability of persistent homology. Small changes in pairwise row distances produce bounded changes in the persistence diagram distance.

\setcounter{theorem}{0}
\begin{proposition}[Stability of task-relative topological distance]
\label{prop:topological-distance-stability}
We fix a projection $i\in\mathcal{I}$ and a task position $r\in\{1,\ldots,T\}$. Let $d_i^{[r-1]}$ and $d_i^{[r]}$ denote the pairwise dissimilarity functions on the consistently indexed row clouds $X_i^{[r-1]}$ and $X_i^{[r]}$. Suppose that $|d_i^{[r]}-d_i^{[r-1]}|_{\infty}\leq\eta$.

Let $\Pi_{i,k}^{[r-1]}:=\operatorname{PD}_k(X_i^{[r-1]})$ and $\Pi_{i,k}^{[r]}:=\operatorname{PD}_k(X_i^{[r]})$ after removing points with infinite death time. Then $d_B(\Pi_{i,k}^{[r-1]},\Pi_{i,k}^{[r]})\leq\eta$. We define the exact task-relative topological distance as $TD_i^{[r]}:=\operatorname{Wass}_p(\Pi_{i,k}^{[r-1]},\Pi_{i,k}^{[r]})$ and let $N_{i,k}^{[r]}:=|\Pi_{i,k}^{[r-1]}|+|\Pi_{i,k}^{[r]}|$ be the total number of finite off-diagonal points in the two diagrams. Then $TD_i^{[r]}\leq\left(N_{i,k}^{[r]}\right)^{1/p}\eta$, where $p$ is the order of the Wasserstein distance. In the experiments, we estimate task-relative topological distance with the sampled sliced-Wasserstein score~\cite{carriere2017sliced} $\widehat{TD}_{i,M}^{[r]}:=\widehat{\operatorname{SW}}_M(\Pi_{i,k}^{[r-1]},\Pi_{i,k}^{[r]})$ where $M$ is the number of sampled projection directions used to approximate the sliced-Wasserstein distance. In our experiments, $M=50$. This score satisfies $\widehat{TD}_{i,M}^{[r]}\leq2\sqrt{2}\,N_{i,k}^{[r]}\eta$.
\end{proposition} 

Due to space limitations, the proof is given in Appendix~\ref{sec:proof}.

\section{Topology-Guided Projection Freezing in Continual Learning}
\label{sec:tda-continual-learning}

Task-relative topological distance quantifies how much each projection changes after learning a task. The remaining question is how this information should be used throughout a continual-learning (CL) sequence. We address this by converting the projection-level distance values into a task-order-dependent construct that we call a \textit{topological profile}, which ranks projections according to their structural sensitivity. The profile is then used to determine which projections remain frozen during subsequent tasks. However, as each CL task changes the model, the profile may need to be updated for the subsequent CL tasks. Accordingly, we define and analyze four CL strategies that apply the same freezing rule but differ in how they maintain the active profile throughout the task sequence: \topol{1} creates a fixed profile, \topol{2} updates the profile after each task, \topol{3} uses a moving average profile, and \topol{4} refreshes the profile only when forgetting exceeds a predefined threshold. We will start by defining our topological profile.

\xhdr{Task-induced topological profile} We construct the freezing decision separately for each projection type $\rho\in\{q,k,v,\mathrm{out}\}$. For a fixed type $\rho$, the active profile $P^{[r-1]}$ assigns one distance score to each layer, yielding $\{TD_{(l,\rho)}^{[r-1]} : l\in\mathcal{L}\}$. Given a freezing budget $B\in\{1,\ldots,L\}$, let $\mathcal{F}_{\rho}^{[r-1]}$ denote the $B$ matrices of type $\rho$ with the largest scores in $P^{[r-1]}$. These matrices exhibit the greatest task-induced topological change and are treated as structurally sensitive. Our main idea is to freeze the highest-distance projections, which maximizes the total topological-profile mass protected under a fixed freezing budget, see Appendix~\ref{sec:profile-reuse-theory}. Applying this rule independently to each projection type gives the complete frozen set $\mathcal{F}^{[r-1]}=\bigcup_{\rho\in\mathcal{P}}\mathcal{F}_{\rho}^{[r-1]}$. Task $\mathcal{D}_{o_r}$ is then learned as $f_{\theta^{[r]}}=\mathrm{FineTune}(f_{\theta^{[r-1]}},\mathcal{D}_{o_r},\mathcal{F}^{[r-1]})$. For each frozen projection $i\in\mathcal{F}^{[r-1]}$, the parameters remain unchanged while learning $\mathcal{D}_{o_r}$, so $W_i^{[r]}=W_i^{[r-1]}$.

\begin{figure*}[t]
\centering
\includegraphics[width=\textwidth]{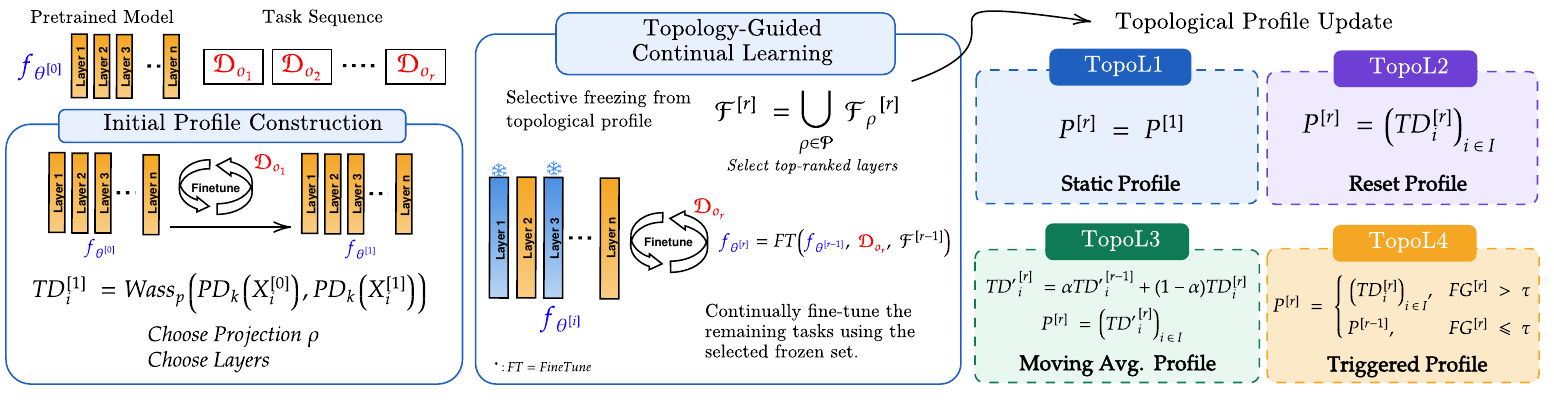}
\caption{\method architecture. \topol{1} and \topol{2} define the two main profile policies: static reuse and task-wise recomputation. \topol{3} and \topol{4} extend these policies through moving-average smoothing and forgetting-triggered updates, respectively.}
\vspace{-10px}
\label{fig:framework}
\end{figure*}

\xhdr{Initial profile construction}
All four variants construct the initial topological profile while learning the first task $\mathcal{D}_{o_1}$. Starting from the pretrained model $f_{\theta^{[0]}}$, we fine-tune all parameters:
$f_{\theta^{[1]}}=\mathrm{FineTune}(f_{\theta^{[0]}},\mathcal{D}_{o_1},\varnothing)$ (\ie we freeze nothing).
For each projection $i\in\mathcal{I}$, we compute the task-induced topological distance
$TD_i^{[1]}=\mathrm{Wass}_p\left(\mathrm{PD}_k(X_i^{[0]}),\mathrm{PD}_k(X_i^{[1]})\right)$,
and define the initial profile as
$P^{[1]}=\left(TD_i^{[1]}\right)_{i\in\mathcal{I}}$. For each projection type $\rho\in\mathcal{P}$, let $\mathcal{F}_{\rho}^{[1]}$ denote the $B$ matrices with the largest scores in $P^{[1]}$. The frozen set for the second task is
$\mathcal{F}^{[1]}=\bigcup_{\rho\in\mathcal{P}}\mathcal{F}_{\rho}^{[1]}$.
The model then learns $\mathcal{D}_{o_2}$ as
$f_{\theta^{[2]}}=\mathrm{FineTune}(f_{\theta^{[1]}},\mathcal{D}_{o_2},\mathcal{F}^{[1]})$.
Figure~\ref{fig:framework} illustrates this initialization and the subsequent profile-maintenance process.

\noindent\textbf{Why four profile policies?}
The four variants use the same topological score, freezing ratio, and projection-selection rule. They differ only in how the freezing profile $P^{[r-1]}$ is created for task $r$. The four variants allow us to address three unresolved properties of topology-guided continual learning. The first is profile stationarity: a profile obtained from the first task may remain informative for later tasks. The second is profile nonstationarity: the set of sensitive projections may change as the model accumulates knowledge. The third is profile-update cost: frequent persistent-homology computation can reduce the training-time benefit obtained through selective freezing.

\topol{1} tests the stationarity of the initial profile. \topol{2} permits complete task-by-task replacement of the active profile. \topol{3} retains information from earlier profiles through temporal smoothing. \topol{4} treats profile recomputation as an event-triggered operation controlled by observed forgetting. The four policies therefore isolate profile reuse, responsiveness to new tasks, temporal persistence, and TDA cost.

\xhdr{\topol{1}: Static topological profile}
\topol{1} uses the initial profile $P^{[1]}$ throughout the complete task sequence. For each projection type $\rho\in\mathcal{P}$, let $\mathcal{F}_{\rho}^{[1]}$ denote the $B$ matrices with the largest scores in $P^{[1]}$. The fixed frozen set is
$\mathcal{F}^{[1]}=\bigcup_{\rho\in\mathcal{P}}\mathcal{F}_{\rho}^{[1]}$.
At every task position $r\in\{2,\ldots,T\}$, the model is updated as
$f_{\theta^{[r]}}=\mathrm{FineTune}(f_{\theta^{[r-1]}},\mathcal{D}_{o_r},\mathcal{F}^{[1]})$.

No new persistence diagrams or Wasserstein distances are computed after the first task (\ie $r\ge 2$); \topol{1} has the lowest recurrent TDA cost.

\xhdr{\topol{2}: Reset topological profile}
For each task position $r\in\{2,\ldots,T\}$, \topol{2} updates the model using the frozen set obtained from the preceding task:
$f_{\theta^{[r]}}=\mathrm{FineTune}(f_{\theta^{[r-1]}},\mathcal{D}_{o_r},\mathcal{F}^{[r-1]})$.


\xhdr{\topol{3}: Averaged topological profile}
\label{topol3-formula}
For each projection $i\in\mathcal{I}$ after learning task $\mathcal{D}_{o_{r-1}}$, an averaged distance score is computed as
${TD^\prime}_i^{[r-1]}=\alpha {TD^\prime}_i^{[r-2]}+(1-\alpha)TD_i^{[r-1]}$,
where $\alpha\in[0,1]$ controls the contribution of earlier task transitions. The active profile is
$P^{[r-1]}=\left({TD^\prime}_i^{[r-1]}\right)_{i\in\mathcal{I}}$. \topol{3} updates the model using the frozen set obtained from the active profile:
$f_{\theta^{[r]}}=\mathrm{FineTune}(f_{\theta^{[r-1]}},\mathcal{D}_{o_r},\mathcal{F}^{[r-1]})$. 


\xhdr{\topol{4}: Forgetting-triggered topological profile}
\label{topol4-formula}
\topol{4} begins with the initial profile $P^{[1]}$ and updates it only when forgetting exceeds a threshold. At task position $r$, the model first learns $\mathcal{D}_{o_r}$ using the frozen set $\mathcal{F}^{[r-1]}$. Let $A_{r,j}$ denote the evaluation performance on task $\mathcal{D}_{o_j}$ after learning the task at position $r$. For $r\geq2$, average forgetting is
$\mathrm{FG}^{[r]}=\frac{1}{r-1}\sum_{j=1}^{r-1}\left(\max_{s\in\{j,\ldots,r\}}A_{s,j}-A_{r,j}\right)$,
with $\mathrm{FG}^{[1]}=0$.

After completing task $\mathcal{D}_{o_r}$, the profile is recomputed only when $\mathrm{FG}^{[r]}>\tau$. In this case, for each projection $i\in\mathcal{I}$, we compute
$TD_i^{[r]}=\mathrm{Wass}_p\left(\mathrm{PD}_k(X_i^{[r-1]}),\mathrm{PD}_k(X_i^{[r]})\right)$
and set
$P^{[r]}=\left(TD_i^{[r]}\right)_{i\in\mathcal{I}}$.
When $\mathrm{FG}^{[r]}\leq\tau$, the active profile remains unchanged, so $P^{[r]}=P^{[r-1]}$. The resulting profile $P^{[r]}$ is used to construct $\mathcal{F}^{[r]}$ for task $\mathcal{D}_{o_{r+1}}$. Task $\mathcal{D}_{o_r}$ is not retrained after the profile update. Pseudocode for all variants is provided in Appendix~\ref{app:pseudo-codes}.

We emphasize that a freezing profile is nothing more than a few layer IDs and projection types to be frozen (\ i.e. K: 1,5,9; Q: 8,9,11). \method does not transfer model weights, parameters, or any other internal representation.

After learning $\mathcal{D}_{o_1}$, we compute the mean task-relative topological distance of each projection family within every attention module. The two lowest-changing families receive the full-freezing budget $B_u=L$, while the two highest-changing families receive the selective budget $B$.  

Due to space limits, we place the theoretical analysis in Appendix~\ref{sec:proof}, where we establish that task-relative topological distance is stable under bounded perturbations of pairwise row relations and that the induced freezing profile is preserved when these perturbations remain below the ranking margin. We also explain why changes in row relations are functionally meaningful and connect them to prior fine-tuning studies on semantic retention, generalization, forgetting, and overfitting.
\vspace{-10px}
 
\section{Experiments}

 \xhdr{Datasets} We evaluate \method on two task sets. The Standard CL benchmark~\cite{zhang2015character} contains four text classification tasks from the CL benchmark datasets: \texttt{DBPedia}, \texttt{Amazon Reviews}, \texttt{Yahoo Answers}, and \texttt{AG News}. Each task uses a balanced training split with 1,000 examples per class and a fixed 7,600-example evaluation split. The Large Number of Tasks benchmark~\cite{razdaibiedina2023progressive} follows a longer 15-task sequence that combines CL benchmark datasets, GLUE tasks, SuperGLUE tasks, and IMDB. Training is capped at 1,000 examples per task, except for smaller datasets such as \texttt{CB} and \texttt{COPA}, where all available training examples are used. Evaluation uses dataset-specific split sizes, as reported in Table~\ref{tab:benchmark-summary}. More details about datasets, including the task orders and the task instructions, are provided in Appendix~\ref{app:datasets}.

\begin{table}[t]
\centering
\scriptsize
\setlength{\tabcolsep}{3pt}
\renewcommand{\arraystretch}{0.9}
\begin{tabularx}{\columnwidth}{lXccc}
\toprule
\textbf{Setting}
& \textbf{Datasets and tasks}
& \textbf{\#}
& \textbf{Train}
& \textbf{Eval} \\
\midrule

Standard CL
& DBpedia, Amazon, Yahoo, and AG News
& 4
& 4K--14K/task
& 7.6K/task \\

Large task sequence
& CL, GLUE, SuperGLUE, and IMDB datasets
& 15
& 250--1K/task
& 56--7K/task \\


\bottomrule
\end{tabularx}
\caption{Summary of the continual-learning benchmarks. Complete dataset-level training and evaluation sizes are reported in Appendix~\ref{app:datasets}.}
\vspace{-10px}
\label{tab:benchmark-summary}
\end{table}
\begin{table*}[t]
\centering
\footnotesize
\setlength{\tabcolsep}{3pt}
\begin{tabular}{l*{16}{c}}
\toprule
\multirow{2}{*}{\textbf{Method}}
& \multicolumn{4}{c}{\textbf{Std. CL Bench. Acc.} $\uparrow$}
& \multicolumn{4}{c}{\textbf{Large \# of Tasks Acc.} $\uparrow$}
& \multicolumn{3}{c}{\textbf{Transfer} $\uparrow$}
& \multicolumn{3}{c}{\textbf{Time (min/order)} $\downarrow$}
& \multicolumn{2}{c}{\textbf{\%} $\downarrow$} \\
\cmidrule(lr){2-5}
\cmidrule(lr){6-9}
\cmidrule(lr){10-12}
\cmidrule(lr){13-15}
\cmidrule(lr){16-17}
& \textbf{O1}
& \textbf{O2}
& \textbf{O3}
& \textbf{Avg.}
& \textbf{O4}
& \textbf{O5}
& \textbf{O6}
& \textbf{Avg.}
& \textbf{Learn.}
& \textbf{BWT}
& \textbf{FWT}
& \textbf{FT 1--3}
& \textbf{FT 4--6}
& \textbf{TDA}
& \textbf{Train.}
& \textbf{Upd.}
\\
\midrule






\graycell{SeqFT}
& \graycell{74.8}
& \graycell{73.7}
& \graycell{{76.0}}
& \graycell{74.9}
& \graycell{\best{74.6}}
& \graycell{{67.1}}
& \graycell{{67.9}}
& \graycell{\second{69.8}}
& \graycell{\second{79.1}}
& \graycell{$-$8.0}
& \graycell{$+$32.4}
& \graycell{\second{4.1}}
& \graycell{\second{1.7}}
& \graycell{N/A}
& \graycell{100.0}
& \graycell{96.5} \\

SeqLoRA
& 75.3
& 75.1
& 75.3
& 75.2
& 60.9
& 59.8
& 68.1
& 62.9
& 69.7
& \second{$-$1.0}
& $+$34.3
& 7.6
& 3.2
& N/A
& \best{0.32}
& 18.0 \\

N-LoRA
& 64.0
& 62.0
& 63.6
& 63.2
& 13.9
& 42.1
& 47.2
& 34.4
& 46.7
& \best{$+$2.0}
& $+$21.1
& 9.5
& 3.9
& N/A
& \best{0.32}
& 17.8 \\

GORP
& 74.0
& {75.1}
& 75.5
& 74.9
& {67.6}
& 62.8
& 42.0
& 57.5
& {76.9}
& $-$12.2
& $+$33.9
& 13.9
& 6.1
& N/A
& \second{6.9}
& {12.0} \\

\midrule

TopoL1 (ours)
& \second{80.0}
& \best{80.6}
& \second{79.0}
& \second{79.9}
& \second{72.5}
& \second{69.6}
& 59.6
& {67.2}
& \second{79.1}
& $-$6.1
& \best{$+$43.2}
& \best{2.5}
& \best{1.2}
& \best{0.1}
& {17.9}
& \best{7.8} \\

TopoL2 (ours)
& \best{80.2}
& \second{80.2}
& \best{80.0}
& \best{80.2}
& \second{72.5}
& \best{72.9}
& \best{70.6}
& \best{72.0}
& \best{79.2}
& {$-$3.5}
& \second{$+$42.7}
& \best{2.5}
& \best{1.2}
& \second{0.7}
& {17.9}
& \second{9.1} \\

\bottomrule
\end{tabular}
\caption{Continual learning performance (accuracy). The \best{best} and \second{second-best} results in each column are shown in blue and purple, respectively; ties receive the same formatting. \topol{1} uses a static profile, and \topol{2} resets the profile. Averages are computed from unrounded results.
}\vspace{-10px}
\label{tab:main-results}
\end{table*}

\xhdr{Models and training procedure}
Following established methods  ~\citep{wang2023orthogonal, wang2025continual}, we use \texttt{T5-Large}~\citep{raffel2020exploring}, an encoder--decoder model with 770M parameters, as our primary backbone for Standard CL and Large Number of Tasks benchmarks. All main continual learning experiments are conducted with sequential one-epoch fine-tuning, where tasks are learned one after another under the same data budgets and task orders. Experimental settings for each experiment are provided in Appendix~\ref{app:experimental-settings}. We additionally conduct experiments with the decoder-only \texttt{Llama-3.2-3B}~\citep{grattafiori2024llama,meta2024llama32} model to examine whether the topology-guided signal also extends to a decoder-only LLM. The Llama model extends our evaluation to contemporary decoder-only architectures with a bigger parameter scale. Detailed information about the Llama experiments is provided in Appendix~\ref{app:large-llm-results}. For \method, persistence diagrams are computed from attention projection weights using cosine distance and H$_0$, and Sliced Wasserstein distances are used to construct layer-freezing profiles. We avoided higher-dimensional homology due to high computational costs. 


\xhdr{Baselines} We compare \method with continual learning baselines, including \textbf{SeqFT}~\cite{de2019episodic}, which continually fine-tunes all model parameters across a sequence of tasks, and \textbf{SeqLoRA}, which trains a single LoRA adapter across the task sequence while keeping the pretrained model parameters frozen. We further compare with state-of-the-art continual learning methods for language models, including \textbf{GORP}~\cite{wang2025continual}, which jointly optimizes low-rank and full-rank parameters within a shared low-rank gradient subspace to reduce interference across tasks, and \textbf{N-LoRA}~\cite{yang2025parameter}, which reduces interference across tasks by constructing non-colliding LoRA parameter subspaces.


All experiments were conducted on NVIDIA H200 GPUs and AMD EPYC 9555 64-Core Processor CPUs. We compute PDs using \texttt{Ripser} and their distances implemented in \texttt{Persim}. Infinite-death points are removed before computing diagram distances. We use the AdamW optimizer and report all hyperparameters in Table~\ref{tab:cl-hyperparameters}. The code and scripts for reproducing our experiments will be made publicly available.


\xhdr{Evaluation Metrics}
In addition to accuracy, we report order-wise accuracy, learning accuracy (Learn), backward transfer (BWT), forward transfer (FWT), trainable percentage (Train.\%), update percentage (Upd.\%), fine-tuning time, and TDA time cost. Learn measures how well the model learns each task when it is first introduced, BWT measures the effect of later tasks on previously learned tasks, and FWT measures how previously learned tasks affect performance on a new task before it is trained. Train.\% denotes the fraction of model parameters optimized during training, whereas Upd.\% denotes the fraction of pretrained model weights that actually change after training. Formal definitions of all evaluation metrics are provided in Appendix~\ref{app:cl-metrics}.

\section{Experimental Results}

The results for the Standard CL benchmark and the Large Number of Tasks benchmark across different task orders are summarized in Table~\ref{tab:main-results}.  Among our variants, \topol{2} achieves the strongest overall performance, reaching average accuracies of $80.2\%$ and $72.0\%$ on the two benchmarks, respectively. This exceeds SeqLoRA, the strongest reproduced parameter-efficient competitor, by 5.0 points on the Standard CL benchmark and 9.1 points on the Large Number of Tasks benchmark. \topol{2} also obtains the highest learning accuracy of 79.2 and substantially improves forward transfer over all baselines. Moreover, it reduces fine-tuning time to 2.5 and 1.2 minutes per order while updating only 9.1\% of the model parameters, demonstrating a favorable balance between continual learning performance and computational efficiency. Complementary layer-level drift curves and heatmaps for SeqFT and \topol{2} are reported in Appendix~\ref{app:topological-drift-plots}.

\begin{table}[!ht]
\centering
\footnotesize
\setlength{\tabcolsep}{3pt}
\begin{tabular}{lcccccccc}
\toprule
\multirow{2}{*}{\textbf{Method}}
& \multicolumn{4}{c}{\textbf{Std. CL Bench. Acc.} $\uparrow$}
& \multicolumn{4}{c}{\textbf{Large \# of Tasks Acc.} $\uparrow$} \\
\cmidrule(lr){2-5}
\cmidrule(lr){6-9}
& \textbf{O1}
& \textbf{O2}
& \textbf{O3}
& \textbf{Avg.}
& \textbf{O4}
& \textbf{O5}
& \textbf{O6}
& \textbf{Avg.} \\
\midrule

TopoL3
& \best{80.0}
& {79.9}
& \best{79.7}
& {79.9}
& {70.8}
& \best{72.6}
& \best{71.8}
& \best{71.7} \\

TopoL4
& \best{80.0}
& \best{80.6}
& {79.6}
& \best{80.1}
& \best{72.6}
& {67.5}
& {68.9}
& {69.7} \\

\bottomrule
\end{tabular}
\caption{Accuracy results for the \topol{3} (averaged) and \topol{4} (forgetting-triggered)  across the two benchmarks.  }
\label{tab:additional-adaptive-variants}
\end{table}

In addition to the main \topol{1} and \topol{2} experiments, we evaluate two adaptive variants, \topol{3} and \topol{4}, as supplementary analyses. As shown in Table~\ref{tab:additional-adaptive-variants}, both variants remain close to \topol{2} on the standard continual learning benchmark, where \topol{2} achieves an average accuracy of 80.2, compared with 79.9 for \topol{3} and 80.1 for \topol{4}. On the large-number-of-tasks benchmark, \topol{3} achieves 71.7, closely approaching the 72.0 obtained by \topol{2}, whereas \topol{4} reaches 69.7. These results confirm that \topol{2} is the strongest model overall.   

\begin{table}[!h]
\centering
\footnotesize
\setlength{\tabcolsep}{5pt}
\begin{tabular}{lcccc}
\toprule
\textbf{Method}
& \textbf{O1}
& \textbf{O2}
& \textbf{O3}
& \textbf{Avg.} \\
\midrule

\graycell{SeqFT}
& \graycell{72.2}
& \graycell{\second{73.6}}
& \graycell{73.0}
& \graycell{73.0} \\

{SeqLoRA}
& {69.1}
& {70.9}
& {72.5}
& {70.8} \\


GORP
& \second{73.2}
& 73.4
& \second{73.7}
& \second{73.4} \\

\topol{2} (ours)
& \best{73.7}
& \best{73.9}
& \best{74.2}
& \best{73.9} \\

\bottomrule
\end{tabular}
\caption{\texttt{Llama-3.2-3B} results on the Standard CL Benchmark across three task orders.  Detailed transfer, runtime, and parameter-efficiency results are reported in Appendix~\ref{app:large-llm-results}.}
\label{tab:llama-main-results}
\vspace{-10px}
\end{table}

We further evaluate \topol{2} (the best model) on the decoder-only \texttt{Llama-3.2-3B} model to assess its generalizability beyond the primary encoder--decoder backbone. Following prior continual-learning protocols~\citep{yang2025parameter,wang2023orthogonal,wang2025continual}, we report results for Orders 1--3 in Table~\ref{tab:llama-main-results}; \topol{2} achieves the best result across all three task orders, with an average accuracy of $73.9\%$. Detailed transfer, runtime, and parameter-efficiency results are provided in Appendix~\ref{app:large-llm-results}.

\xhdr{Freezing component analysis} We examine how the scope of topology-guided freezing affects \topol{2} continual-learning performance. This experiment differs from a conventional ablation: removing an attention component means that it is no longer frozen and remains trainable. Such variants therefore have greater adaptation capacity than the \topol{2}. As shown in Table~\ref{tab:attention-freezing-scope}, restricting freezing to encoder and decoder self-attention gives the highest average accuracy of $80.3\%$, but increases the updated-parameter fraction from $9.1\%$ to $9.6\%$. Applying freezing to all three attention groups retains comparable accuracy while producing the smallest updated-parameter fraction. We therefore use the complete Enc+Dec+Cross configuration as the default \topol{2} setting.

\begin{table}[!ht]
\centering
\small
\setlength{\tabcolsep}{2.5pt}
\begin{tabular}{lccccc}
\toprule
\multirow{2}{*}{\textbf{Frozen attention scope}}
& \multicolumn{4}{c}{\textbf{Std. CL Benchmark} $\uparrow$}
& \multirow{2}{*}{\textbf{Upd. \%} $\downarrow$} \\
\cmidrule(lr){2-5}
& \textbf{O1}
& \textbf{O2}
& \textbf{O3}
& \textbf{Avg.}
& \\
\midrule
Enc+Dec+Cross (TopoL2)
& 80.2 & 80.2 & 80.0 & 80.2 & \textbf{9.1} \\

Enc+Dec
& 80.3 & 80.1 & 80.4 & 80.3 & 9.6 \\

Enc+Cross
& 79.7 & 80.1 & 79.7 & 79.8 & 9.5 \\

Dec+Cross
& 79.6 & 80.7 & 80.3 & 80.2 & 9.8 \\
\bottomrule
\end{tabular}
\caption{Attention freezing-scope ablation for TopoL2 encoder self-attention, decoder self-attention, and encoder--decoder cross-attention. Averages are computed from unrounded results.}
\vspace{-10px}
\label{tab:attention-freezing-scope}
\end{table}

\begin{figure}[!t]
\centering
\includegraphics[width=\linewidth]{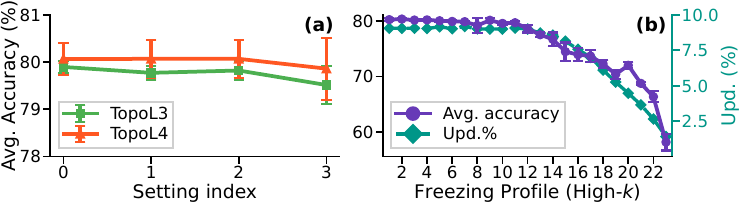}
  \caption{
    \textbf{(a)~\topol{3}/\topol{4}:} sensitivity to moving average~($\alpha$) and forgetting threshold~($\tau$);
    setting index 0--3 maps to $\alpha \in \{0.3, 0.5, 0.7, 0.9\}$ and
    $\tau \in \{0.001, 0.003, 0.005, 0.007\}$, respectively.
    \textbf{(b)~Freezing profile:} \topol{2} average accuracy (purple) and updated-parameter fraction
    Upd.\% (teal, right axis) vs.\ High-$k$ freezing profile.
  }
  \vspace{-10px}
\label{fig:all-sensitivity}
\end{figure}

\xhdr{\topol{3} and \topol{4} sensitivity}
We also analyze the method-specific hyperparameters of \topol{3} and \topol{4}. For \topol{3}, we vary the moving average parameter $\alpha \in \{0.3,0.5,0.7,0.9\}$; for \topol{4}, we vary the forgetting threshold $\tau \in \{0.001,0.003,0.005,0.007\}$. As shown in Figure~\ref{fig:all-sensitivity} (a), both variants remain relatively stable across the tested values, indicating that the proposed profile-update mechanisms are not overly sensitive to a narrow hyperparameter choice. We therefore use these settings in the main experiments.  The full results are reported in Appendix~\ref{app:topol34-sensitivity}.

\xhdr{Freezing-profile sensitivity}
Additionally, we analyze the sensitivity of \topol{2} to different freezing profiles by varying the number of topologically selected layers frozen per projection from High-1 to High-23. As shown in Figure~\ref{fig:all-sensitivity} (b), average accuracy remains near 80\% from High-1 to High-11, then declines as more layers are frozen. We use High-3 in the main experiments because it maintains strong accuracy while reducing the updatable parameters. The details of the freezing profile sensitivity experiment are provided in Appendix~\ref{app:freezing-profile}.



\xhdr{Block-Level Wasserstein analysis} For each task order, we split the training stream into consecutive 1K-example blocks and fine-tune sequentially for 33 updates. After each block, we compute the $H_0$ Wasserstein distance between successive model states. Figure~\ref{fig:block-wasserstein} shows the largest topological change in the first block and task-order-dependent distance patterns, suggesting that TDA can support data-efficient fine-tuning and block-level analysis of model adaptation. 

\section{Conclusion}
We introduced \method, a topology-guided continual learning approach that measures task-induced changes in attention projection geometry and uses them to construct selective freezing profiles. \method improves average accuracy over sequential full fine-tuning and LoRA by $5.3$ and $5.0$ points on the standard benchmark, and by $2.2$ and $9.1$ points on the large-task benchmark. Across its variants, it changes only $9.1\%$ of pretrained parameters while reducing fine-tuning time. These results support topological weight geometry as an effective model-specific signal for continual adaptation.


\bibliographystyle{icml2027}
\bibliography{topolearner}

\clearpage
\appendix

\setlength{\floatsep}{8pt plus 2pt minus 2pt}
\setlength{\textfloatsep}{10pt plus 2pt minus 2pt}
\setlength{\intextsep}{8pt plus 2pt minus 2pt}
\setlength{\dblfloatsep}{8pt plus 2pt minus 2pt}
\setlength{\dbltextfloatsep}{10pt plus 2pt minus 2pt}
 
\section*{Appendix}
\label{Appendix}
\setcounter{secnumdepth}{1}





\section{Propositions and Theorems}
\label{sec:proof}
\setcounter{theorem}{0}
This section formalizes two aspects of \method. First, we show that task-relative topological distance is stable under bounded perturbations of the pairwise row dissimilarities used to construct the Vietoris--Rips filtration. Second, we interpret a freezing profile as a budgeted selection rule and give conditions under which a static or rolling profile selects the same projection matrices as a task-specific profile.

\begin{proposition}[Stability of task-relative topological distance]
\label{prop:topological-distance-stability-app}
We fix a projection $i\in\mathcal{I}$ and a task position $r\in\{1,\ldots,T\}$. Let $d_i^{[r-1]}$ and $d_i^{[r]}$ denote the pairwise dissimilarity functions on the consistently indexed row clouds $X_i^{[r-1]}$ and $X_i^{[r]}$. Suppose that $|d_i^{[r]}-d_i^{[r-1]}|_{\infty}\leq\eta$.

Let $\Pi_{i,k}^{[r-1]}:=\operatorname{PD}_k(X_i^{[r-1]})$ and $\Pi_{i,k}^{[r]}:=\operatorname{PD}_k(X_i^{[r]})$ after removing points with infinite death time. Then $d_B(\Pi_{i,k}^{[r-1]},\Pi_{i,k}^{[r]})\leq\eta$.

We define the exact task-relative topological distance as $TD_i^{[r]}:=\operatorname{Wass}_p(\Pi_{i,k}^{[r-1]},\Pi_{i,k}^{[r]})$ and let $N_{i,k}^{[r]}:=|\Pi_{i,k}^{[r-1]}|+|\Pi_{i,k}^{[r]}|$ be the total number of finite off-diagonal points in the two diagrams. Then $TD_i^{[r]}\leq\left(N_{i,k}^{[r]}\right)^{1/p}\eta$, where $p$ is the order of the Wasserstein distance.

In the experiments, we estimate task-relative topological distance with the sampled sliced-Wasserstein score $\widehat{TD}_{i,M}^{[r]}:=\widehat{\operatorname{SW}}_M(\Pi_{i,k}^{[r-1]},\Pi_{i,k}^{[r]})$ where $M$ is the number of sampled projection directions used to approximate the sliced-Wasserstein distance. In our experiments, $M=50$. This score satisfies $\widehat{TD}_{i,M}^{[r]}\leq2\sqrt{2}\,N_{i,k}^{[r]}\eta$.
\end{proposition}

\begin{proof}
For every simplex $\sigma$ on the common vertex set, we define the filtration values $f_{r-1}(\sigma):=\max_{a,b\in\sigma}d_i^{[r-1]}(a,b)$ and $f_r(\sigma):=\max_{a,b\in\sigma}d_i^{[r]}(a,b)$. The assumption gives $|f_r(\sigma)-f_{r-1}(\sigma)|\leq\eta$ for every simplex $\sigma$.

Consequently, $\operatorname{VR}_{\epsilon}(X_i^{[r-1]})\subseteq\operatorname{VR}_{\epsilon+\eta}(X_i^{[r]})$ and $\operatorname{VR}_{\epsilon}(X_i^{[r]})\subseteq\operatorname{VR}_{\epsilon+\eta}(X_i^{[r-1]})$ for every $\epsilon\geq0$. The two filtrations are therefore $\eta$-interleaved. Persistence stability gives $d_B(\Pi_{i,k}^{[r-1]},\Pi_{i,k}^{[r]})\leq\eta$.

Consider a bottleneck matching that attains this bound after the required diagonal copies are added. Each matched pair has $\ell_{\infty}$ cost at most $\eta$, and the matching contains at most $N_{i,k}^{[r]}$ finite-cost pairs. Therefore, $TD_i^{[r]}\leq\left(N_{i,k}^{[r]}\eta^p\right)^{1/p}=\left(N_{i,k}^{[r]}\right)^{1/p}\eta$.

For $p=1$, the same matching gives $\operatorname{Wass}_1(\Pi_{i,k}^{[r-1]},\Pi_{i,k}^{[r]})\leq N_{i,k}^{[r]}\eta$. For each sampled projection direction, the corresponding one-dimensional transport cost is at most $2\sqrt{2}\operatorname{Wass}_1(\Pi_{i,k}^{[r-1]},\Pi_{i,k}^{[r]})$~\cite{carriere2017sliced}. Averaging over the $M$ sampled directions preserves this bound. Hence, $\widehat{TD}_{i,M}^{[r]}\leq2\sqrt{2}\operatorname{Wass}_1(\Pi_{i,k}^{[r-1]},\Pi_{i,k}^{[r]})\leq2\sqrt{2}\,N_{i,k}^{[r]}\eta$.
\end{proof}

The proposition establishes stability for the exact Wasserstein definition of $TD_i^{[r]}$ and for the sampled sliced-Wasserstein score used in the implementation.

\section{Formal Interpretation of Profile Reuse}
\label{sec:profile-reuse-theory}

We next give conditions under which a previously constructed topological profile selects the same projection matrices as a task-specific profile.

Let $\mathcal{A}$ denote the set of attention modules and let $\mathcal{R}:=\{q,k,v,o\}$ denote the projection types. A projection family is a pair $u=(a,\rho)\in\mathcal{U}:=\mathcal{A}\times\mathcal{R}$. T5-Large contains encoder self-attention, decoder self-attention, and encoder--decoder cross-attention modules. A decoder-only model contains a single self-attention module.

For projection family $u$ and task position $r$, let $TD_{u,l}^{[r]}$ denote the task-relative topological distance of layer $l$. The corresponding layer-level profile is $\boldsymbol{TD}_u^{[r]}:=(TD_{u,1}^{[r]},\ldots,TD_{u,L}^{[r]})\in\mathbb{R}_{\geq0}^{L}$.

The theoretical results below apply to any nonnegative profile vector. Thus, $\boldsymbol{TD}_u^{[r]}$ can denote the exact Wasserstein profile in the analysis or the sampled sliced-Wasserstein profile used in the experiments.

We assign a family-specific freezing budget $B_u$. For each attention module, the two projection families with the smallest mean task-relative topological distance are fully frozen, so $B_u=L$. The two families with the largest mean distance use the selective High-$k$ budget, so $B_u=k$. For T5-Large, this rule assigns full freezing to the $v$ and $o$ families and selective freezing to the $q$ and $k$ families across encoder self-attention, decoder self-attention, and cross-attention. The results below analyze layer selection conditional on the assigned budget $B_u$.

For a profile $\boldsymbol{TD}:=(TD_1,\ldots,TD_L)\in\mathbb{R}^{L}$, let $\operatorname{Top}_{B}(\boldsymbol{TD})$ denote the indices of its $B$ largest entries under a fixed deterministic tie-breaking rule. For a set $F\subseteq\{1,\ldots,L\}$, define its captured profile mass as $\Phi(\boldsymbol{TD},F):=\sum_{l\in F}TD_l$.

\begin{proposition}[Budget-optimal profile protection]
\label{prop:budget-optimal}
For any profile $\boldsymbol{TD}\in\mathbb{R}^{L}$ and budget $B\in\{1,\ldots,L\}$, the set $F_{\boldsymbol{TD}}:=\operatorname{Top}_{B}(\boldsymbol{TD})$ maximizes $\Phi(\boldsymbol{TD},F)$ over all sets $F\subseteq\{1,\ldots,L\}$ satisfying $|F|=B$.
\end{proposition}

\begin{proof}
Suppose that a size-$B$ set $F$ excludes an index $i\in F_{\boldsymbol{TD}}$ and includes an index $j\notin F_{\boldsymbol{TD}}$. By construction, $TD_i\geq TD_j$. Replacing $j$ with $i$ does not decrease $\Phi(\boldsymbol{TD},F)$. Repeating this exchange produces $F_{\boldsymbol{TD}}$.
\end{proof}

Proposition~\ref{prop:budget-optimal} gives the exact meaning of high-distance freezing. Among all sets with the same budget, it freezes the matrices with the largest total task-relative topological distance.

\begin{theorem}[Profile reuse under task-relative distance perturbations]
\label{thm:profile-reuse}
Let $\boldsymbol{TD},\widetilde{\boldsymbol{TD}}\in\mathbb{R}^{L}$ be two topological profiles for the same projection family, let $B\in\{1,\ldots,L\}$, and define $\varepsilon:=|\boldsymbol{TD}-\widetilde{\boldsymbol{TD}}|_{\infty}$. Let $F_{\boldsymbol{TD}}:=\operatorname{Top}_{B}(\boldsymbol{TD})$ and $F_{\widetilde{\boldsymbol{TD}}}:=\operatorname{Top}_{B}(\widetilde{\boldsymbol{TD}})$. Then $\Phi(\widetilde{\boldsymbol{TD}},F_{\boldsymbol{TD}})\geq\Phi(\widetilde{\boldsymbol{TD}},F_{\widetilde{\boldsymbol{TD}}})-2B\varepsilon$.

If $B<L$, write the entries of $\boldsymbol{TD}$ in decreasing order as $TD_{(1)}\geq\cdots\geq TD_{(L)}$ and define the selection margin as $g_B(\boldsymbol{TD}):=TD_{(B)}-TD_{(B+1)}$. If $g_B(\boldsymbol{TD})>2\varepsilon$, then $F_{\boldsymbol{TD}}=F_{\widetilde{\boldsymbol{TD}}}$.
\end{theorem}

\begin{proof}
Since $|TD_l-\widetilde{TD}_l|\leq\varepsilon$ for every layer $l$, every size-$B$ set $F$ satisfies $|\Phi(\boldsymbol{TD},F)-\Phi(\widetilde{\boldsymbol{TD}},F)|\leq B\varepsilon$. Proposition~\ref{prop:budget-optimal} gives $\Phi(\boldsymbol{TD},F_{\boldsymbol{TD}})\geq\Phi(\boldsymbol{TD},F_{\widetilde{\boldsymbol{TD}}})$. Therefore, $\Phi(\widetilde{\boldsymbol{TD}},F_{\boldsymbol{TD}})\geq\Phi(\boldsymbol{TD},F_{\boldsymbol{TD}})-B\varepsilon\geq\Phi(\boldsymbol{TD},F_{\widetilde{\boldsymbol{TD}}})-B\varepsilon\geq\Phi(\widetilde{\boldsymbol{TD}},F_{\widetilde{\boldsymbol{TD}}})-2B\varepsilon$.

For the second claim, take any $i\in F_{\boldsymbol{TD}}$ and $j\notin F_{\boldsymbol{TD}}$. Then $TD_i-TD_j\geq g_B(\boldsymbol{TD})$. Hence, $\widetilde{TD}_i-\widetilde{TD}_j\geq TD_i-TD_j-2\varepsilon\geq g_B(\boldsymbol{TD})-2\varepsilon>0$. Every selected index remains above every unselected index under $\widetilde{\boldsymbol{TD}}$, which gives $F_{\boldsymbol{TD}}=F_{\widetilde{\boldsymbol{TD}}}$.
\end{proof}

To state the consequences for TopoL1 and TopoL2, let $\bar{\boldsymbol{TD}}_u^{[r]}$ denote the reference task-relative topological profile obtained by learning task $\mathcal{D}_{o_r}$ from the same incoming checkpoint without topology-guided freezing. This reference profile is used only for analysis.

\begin{corollary}[Static profile reuse in TopoL1]
\label{cor:topol1}
For projection family $u$, let $F_{u,\mathrm{L1}}:=\operatorname{Top}_{B_u}(\bar{\boldsymbol{TD}}_u^{[1]})$ and let $F_u^{[r]}:=\operatorname{Top}_{B_u}(\bar{\boldsymbol{TD}}_u^{[r]})$ be the task-specific reference set at position $r$.

If $|\bar{\boldsymbol{TD}}_u^{[r]}-\bar{\boldsymbol{TD}}_u^{[1]}|_{\infty}\leq\varepsilon_{u,r}$, then $\Phi(\bar{\boldsymbol{TD}}_u^{[r]},F_{u,\mathrm{L1}})\geq\Phi(\bar{\boldsymbol{TD}}_u^{[r]},F_u^{[r]})-2B_u\varepsilon_{u,r}$.

If $B_u<L$ and $g_{B_u}(\bar{\boldsymbol{TD}}_u^{[1]})>2\varepsilon_{u,r}$, then $F_{u,\mathrm{L1}}=F_u^{[r]}$.
\end{corollary}

\begin{proof}
We apply Theorem~\ref{thm:profile-reuse} with $\boldsymbol{TD}=\bar{\boldsymbol{TD}}_u^{[1]}$ and $\widetilde{\boldsymbol{TD}}=\bar{\boldsymbol{TD}}_u^{[r]}$.
\end{proof}

Corollary~\ref{cor:topol1} states when the first-task profile continues to identify the matrices selected by a task-specific reference profile. It does not require the complete layer rankings to be identical. It requires only that the selection margin at budget $B_u$ exceed the profile perturbation.

\begin{corollary}[Rolling profile reuse in TopoL2]
\label{cor:topol2}
Let $\boldsymbol{TD}_u^{[r]}$ be the profile observed after learning task $\mathcal{D}_{o_r}$ and let $F_{u,\mathrm{L2}}^{[r]}:=\operatorname{Top}_{B_u}(\boldsymbol{TD}_u^{[r]})$ be the set frozen while learning $\mathcal{D}_{o_{r+1}}$. Let $F_u^{[r+1]}:=\operatorname{Top}_{B_u}(\bar{\boldsymbol{TD}}_u^{[r+1]})$.

If $|\bar{\boldsymbol{TD}}_u^{[r+1]}-\boldsymbol{TD}_u^{[r]}|_{\infty}\leq\varepsilon_{u,r+1}$, then $\Phi(\bar{\boldsymbol{TD}}_u^{[r+1]},F_{u,\mathrm{L2}}^{[r]})\geq\Phi(\bar{\boldsymbol{TD}}_u^{[r+1]},F_u^{[r+1]})-2B_u\varepsilon_{u,r+1}$.

If $B_u<L$ and $g_{B_u}(\boldsymbol{TD}_u^{[r]})>2\varepsilon_{u,r+1}$, then $F_{u,\mathrm{L2}}^{[r]}=F_u^{[r+1]}$.
\end{corollary}

\begin{proof}
Apply Theorem~\ref{thm:profile-reuse} with $\boldsymbol{TD}=\boldsymbol{TD}_u^{[r]}$ and $\widetilde{\boldsymbol{TD}}=\bar{\boldsymbol{TD}}_u^{[r+1]}$.
\end{proof}

Corollary~\ref{cor:topol2} states when the profile obtained from the preceding task identifies the matrices selected by the next task-specific reference profile.

\begin{corollary}[Exact topological preservation by freezing]
\label{cor:zero-distance}
If projection matrix $i$ is frozen while learning task $\mathcal{D}_{o_r}$, then $W_i^{[r]}=W_i^{[r-1]}$, $X_i^{[r]}=X_i^{[r-1]}$, and $TD_i^{[r]}=0$. The sampled experimental score also satisfies $\widehat{TD}_{i,M}^{[r]}=0$.

Consequently, TopoL1 gives $TD_i^{[r]}=0$ for every $i\in\mathcal{F}^{[1]}$ and $r\in\{2,\ldots,T\}$. TopoL2 gives $TD_i^{[r+1]}=0$ for every $i\in\mathcal{F}^{[r]}$.
\end{corollary}

\begin{proof}
Freezing leaves every entry of $W_i$ unchanged. Its row cloud and persistence diagram are therefore unchanged. Both the exact Wasserstein distance and the sampled sliced-Wasserstein distance between the two diagrams are zero.
\end{proof}

\subsection*{Functional Interpretation of Changes in Row-Cloud Topology}
\label{rem:functional-row-geometry}
Consider a linear projection $y=Wx$. If $w_i$ denotes the $i$th row of $W$, then the corresponding output coordinate is $y_i=w_i^\top x$. For input covariance $\Sigma_x$, the covariance between two output coordinates is $\operatorname{Cov}(y_i,y_j)=w_i^\top\Sigma_x w_j$. Pairwise row relations therefore determine how the projection outputs co-vary and whether their output directions are redundant or distinct. The row Gram matrix $WW^\top$ gives the special case $\Sigma_x=I$, while cosine dissimilarity removes differences caused only by row scale.

Two matrices can consequently have similar elementwise update magnitudes while undergoing different structural changes. One update may preserve the relative directions among the rows, whereas another may rotate the rows and change the relations among output channels. The preceding stability result shows that small perturbations of these pairwise row relations produce bounded changes in the resulting topological distance.

This interpretation is consistent with prior studies of constrained fine-tuning. \citet{kumar2022fine} show that unrestricted fine-tuning can distort pretrained features and reduce out-of-distribution performance. Orthogonal Fine-Tuning preserves hyperspherical energy, which summarizes pairwise neuron relations on the unit hypersphere, and reports that this preservation helps retain pretrained semantic behavior~\citep{qiu2023controlling}. BOFT extends this orthogonal parameterization through butterfly factorization and evaluates it across language, vision, and diffusion models~\citep{liu2024parameter}. RoPO reports a positive association between changes in hyperspherical energy and preference-optimization overfitting and uses constrained weight rotations to preserve pretrained expressive capacity~\citep{yang2024orthogonal}.

\method measures a related geometric phenomenon through the $H_0$ persistence of the cosine row cloud. Its persistence diagram records the scales at which row directions merge into connected groups, and task-relative topological distance measures how this multiscale organization changes during fine-tuning. The score can therefore distinguish updates with similar elementwise magnitudes but different changes in pairwise row relations. We do not claim that this statistic gives a complete causal account of model behavior or that topology is the only valid structural descriptor. It provides a stable, scale-insensitive matrix-level signal for changes in row geometry, which prior fine-tuning studies connect to semantic preservation, generalization, forgetting, and overfitting.

\section{\method Algorithms}
\label{app:pseudo-codes}

This appendix provides pseudocode for the four \method variants. The profile
$P^{[r]}$ contains the projection-level distance scores computed after task
$\mathcal{D}_{o_r}$. Given $P^{[r]}$, the frozen set
$\mathcal{F}^{[r]}$ is formed by selecting, independently for each projection
type $\rho\in\mathcal{P}$, the $B$ matrices with the largest scores. The
operation $\Call{FineTune}{f_{\theta},\mathcal{D},\mathcal{F}}$ trains the
model while keeping the projections in $\mathcal{F}$ frozen. For readability, the algorithms use the exact Wasserstein notation. In our implementation, these distances are computed using the sampled sliced-Wasserstein score with
$M=50$ in homological dimension $H_0$.

\begin{algorithm}[!ht]
\caption{Shared initialization for \topol{1}--TopoL4}
\label{alg:shared-setup}
\begin{algorithmic}[1]
\Require Pretrained model $f_{\theta^{[0]}}$, tasks $\{\mathcal{D}_{o_r}\}_{r=1}^{T}$, budget $B$
\State $f_{\theta^{[1]}}
\gets
\Call{FineTune}{f_{\theta^{[0]}},\mathcal{D}_{o_1},\varnothing}$
\State $P^{[1]}
\gets
\left(
\mathrm{Wass}_p
\left(
\mathrm{PD}_k(X_i^{[0]}),
\mathrm{PD}_k(X_i^{[1]})
\right)
\right)_{i\in\mathcal{I}}$
\State Construct $\mathcal{F}^{[1]}$ from $P^{[1]}$ using budget $B$
\Ensure $f_{\theta^{[1]}}$, $P^{[1]}$, and $\mathcal{F}^{[1]}$
\end{algorithmic}
\end{algorithm}


\begin{algorithm}[!ht]
\caption{\topol{1}: Static topological profile}
\label{alg:topol1}
\begin{algorithmic}[1]
\Require $f_{\theta^{[1]}}$, task sequence, frozen set $\mathcal{F}^{[1]}$
\For{$r=2$ to $T$}
    \State $f_{\theta^{[r]}}
    \gets
    \Call{FineTune}
    {f_{\theta^{[r-1]}},\mathcal{D}_{o_r},\mathcal{F}^{[1]}}$
\EndFor
\Ensure $f_{\theta^{[T]}}$
\end{algorithmic}
\end{algorithm}


\begin{algorithm}[!ht]
\caption{\topol{2}: Reset topological profile}
\label{alg:topol2}
\begin{algorithmic}[1]
\Require $f_{\theta^{[1]}}$, task sequence, $\mathcal{F}^{[1]}$, budget $B$
\For{$r=2$ to $T$}
    \State $f_{\theta^{[r]}}
    \gets
    \Call{FineTune}
    {f_{\theta^{[r-1]}},\mathcal{D}_{o_r},\mathcal{F}^{[r-1]}}$
    \If{$r<T$}
        \State $P^{[r]}
        \gets
        \left(
        \mathrm{Wass}_p
        \left(
        \mathrm{PD}_k(X_i^{[r-1]}),
        \mathrm{PD}_k(X_i^{[r]})
        \right)
        \right)_{i\in\mathcal{I}}$
        \State Construct $\mathcal{F}^{[r]}$ from $P^{[r]}$ using budget $B$
    \EndIf
\EndFor
\Ensure $f_{\theta^{[T]}}$
\end{algorithmic}
\end{algorithm}


\begin{algorithm}[!ht]
\caption{\topol{3}: Averaged topological profile}
\label{alg:topol3}
\begin{algorithmic}[1]
\Require $f_{\theta^{[1]}}$, task sequence, $P^{[1]}$,
$\mathcal{F}^{[1]}$, budget $B$, coefficient $\alpha$
\State ${TD^\prime}_i^{[1]} \gets TD_i^{[1]}$ for all $i\in\mathcal{I}$
\For{$r=2$ to $T$}
    \State $f_{\theta^{[r]}}
    \gets
    \Call{FineTune}
    {f_{\theta^{[r-1]}},\mathcal{D}_{o_r},\mathcal{F}^{[r-1]}}$
    \If{$r<T$}
        \State $TD_i^{[r]}
        \gets
        \mathrm{Wass}_p
        \left(
        \mathrm{PD}_k(X_i^{[r-1]}),
        \mathrm{PD}_k(X_i^{[r]})
        \right)$ for all $i\in\mathcal{I}$
        \State ${TD^\prime}_i^{[r]}
        \gets
        \alpha {TD^\prime}_i^{[r-1]}
        +(1-\alpha)TD_i^{[r]}$
        \State $P^{[r]}
        \gets
        \left({TD^\prime}_i^{[r]}\right)_{i\in\mathcal{I}}$
        \State Construct $\mathcal{F}^{[r]}$ from $P^{[r]}$ using budget $B$
    \EndIf
\EndFor
\Ensure $f_{\theta^{[T]}}$
\end{algorithmic}
\end{algorithm}


\begin{algorithm}[!ht]
\caption{TopoL4: Forgetting-triggered topological profile}
\label{alg:topol4}
\begin{algorithmic}[1]
\Require $f_{\theta^{[1]}}$, task sequence, $P^{[1]}$,
$\mathcal{F}^{[1]}$, budget $B$, threshold $\tau$
\For{$r=2$ to $T$}
    \State $f_{\theta^{[r]}}
    \gets
    \Call{FineTune}
    {f_{\theta^{[r-1]}},\mathcal{D}_{o_r},\mathcal{F}^{[r-1]}}$
    \State Evaluate $A_{r,j}$ for $j=1,\ldots,r$
    \State $\mathrm{FG}^{[r]}
    \gets
    \dfrac{1}{r-1}
    \displaystyle\sum_{j=1}^{r-1}
    \left(
    \displaystyle\max_{s\in\{j,\ldots,r\}}A_{s,j}
    -
    A_{r,j}
    \right)$
    \If{$r<T$}
        \If{$\mathrm{FG}^{[r]}>\tau$}
            \State $P^{[r]}
            \gets
            \left(
            \mathrm{Wass}_p
            \left(
            \mathrm{PD}_k(X_i^{[r-1]}),
            \mathrm{PD}_k(X_i^{[r]})
            \right)
            \right)_{i\in\mathcal{I}}$
            \State Construct $\mathcal{F}^{[r]}$ from $P^{[r]}$ using budget $B$
        \Else
            \State $P^{[r]}\gets P^{[r-1]}$,
            $\mathcal{F}^{[r]}\gets\mathcal{F}^{[r-1]}$
        \EndIf
    \EndIf
\EndFor
\Ensure $f_{\theta^{[T]}}$
\end{algorithmic}
\end{algorithm}


\FloatBarrier
\section{Experimental Benchmarks}
\label{app:datasets}

Following previous continual learning studies~\citep{wang2025continual}, we evaluate \method on two established benchmarks: The Standard CL Benchmark~\citep {zhang2015character} and the Large Number of Tasks benchmark~\citep{razdaibiedina2023progressive}. Table~\ref{tab:task_instructions} presents the instructions used for each language task category, Table~\ref{tab:task_sequences} lists the language task sequences used in each order, and Table~\ref{tab:datasets} summarizes the datasets. Accuracy is used as the evaluation metric for all tasks.

\begin{table}[!ht]
\centering
\begin{tabular}{p{1.2cm}p{6cm}}
\toprule
\textbf{Task} & \textbf{Instruction} \\
\midrule
NLI & What is the logical relationship between Sentence 1 and Sentence 2? Choose one option. \\
QQP & Do the two sentences have the same meaning? Choose one option. \\
SC & What is the sentiment of the following text? Choose one option. \\
TC & What is the topic of the following text? Choose one option. \\
BoolQ & According to the passage, is the question true or false? Choose one option. \\
MultiRC & According to the passage and question, is the candidate answer true or false? Choose one option. \\
WiC & Is the target word used with the same meaning in both sentences? Choose one option. \\
\bottomrule
\end{tabular}
\caption{Task instructions used for different task categories.}
\label{tab:task_instructions}
\end{table}
\begin{table}[!ht]
\centering
\footnotesize
\setlength{\tabcolsep}{3pt}
\begin{tabular}{p{0.9cm}p{6cm}}
\toprule
\textbf{Order} & \textbf{Task Sequence} \\
\midrule
1 & DBPedia $\rightarrow$ Amazon $\rightarrow$ Yahoo $\rightarrow$ AGNews \\
2 & DBPedia $\rightarrow$ Amazon $\rightarrow$ AGNews $\rightarrow$ Yahoo \\
3 & Yahoo $\rightarrow$ Amazon $\rightarrow$ AGNews $\rightarrow$ DBPedia \\
\midrule
4 & MNLI $\rightarrow$ CB $\rightarrow$ WiC $\rightarrow$ COPA $\rightarrow$ QQP $\rightarrow$ BoolQ $\rightarrow$ RTE $\rightarrow$ IMDB $\rightarrow$ Yelp $\rightarrow$ Amazon $\rightarrow$ SST-2 $\rightarrow$ DBPedia $\rightarrow$ AGNews $\rightarrow$ MultiRC $\rightarrow$ Yahoo \\
5 & MultiRC $\rightarrow$ BoolQ $\rightarrow$ WiC $\rightarrow$ MNLI $\rightarrow$ CB $\rightarrow$ COPA $\rightarrow$ QQP $\rightarrow$ RTE $\rightarrow$ IMDB $\rightarrow$ SST-2 $\rightarrow$ DBPedia $\rightarrow$ AGNews $\rightarrow$ Yelp $\rightarrow$ Amazon $\rightarrow$ Yahoo \\
6 & Yelp $\rightarrow$ Amazon $\rightarrow$ MNLI $\rightarrow$ CB $\rightarrow$ COPA $\rightarrow$ QQP $\rightarrow$ RTE $\rightarrow$ IMDB $\rightarrow$ SST-2 $\rightarrow$ DBPedia $\rightarrow$ AGNews $\rightarrow$ Yahoo $\rightarrow$ MultiRC $\rightarrow$ BoolQ $\rightarrow$ WiC \\
\bottomrule
\end{tabular}
\caption{Task orders used in CL Benchmark experiments.}
\label{tab:task_sequences}
\end{table}
\begin{table*}[!ht]
\centering
\footnotesize
\setlength{\tabcolsep}{3pt}
\renewcommand{\arraystretch}{1.05}
\begin{tabular}{
    p{2cm}
    p{2cm}
    p{4cm}
    p{3cm}
    r
    r
    r
}
\toprule
\textbf{Benchmark} &
\textbf{Dataset} &
\textbf{Task} &
\textbf{Domain} &
\textbf{\# Classes} &
\textbf{Train Size} &
\textbf{Eval Size} \\
\midrule

\multicolumn{7}{l}{\textit{Standard CL benchmark}} \\
CL & \texttt{DBpedia} & Topic classification
& Wikipedia & 14 & 14,000 & 7,600 \\

CL & \texttt{Amazon} & Sentiment classification
& Amazon reviews & 5 & 5,000 & 7,600 \\

CL & \texttt{Yahoo} & Topic classification
& Yahoo Q\&A & 10 & 10,000 & 7,600 \\

CL & \texttt{AG News} & Topic classification
& News & 4 & 4,000 & 7,600 \\

\midrule

\multicolumn{7}{l}{\textit{Large Number of Tasks benchmark}} \\
CL & \texttt{DBpedia} & Topic classification
& Wikipedia & 14 & 1,000 & 7,000 \\

CL & \texttt{Amazon} & Sentiment classification
& Amazon reviews & 5 & 1,000 & 2,500 \\

CL & \texttt{Yahoo} & Topic classification
& Yahoo Q\&A & 10 & 1,000 & 5,000 \\

CL & \texttt{AG News} & Topic classification
& News & 4 & 1,000 & 2,000 \\

CL & \texttt{Yelp} & Sentiment classification
& Yelp reviews & 5 & 1,000 & 2,500 \\

GLUE & \texttt{MNLI} & Natural language inference
& Various & 3 & 1,000 & 1,500 \\

GLUE & \texttt{QQP} & Paraphrase detection
& Quora & 2 & 1,000 & 1,000 \\

GLUE & \texttt{SST-2} & Sentiment classification
& Movie reviews & 2 & 1,000 & 872 \\

GLUE & \texttt{RTE} & Natural language inference
& News and Wikipedia & 2 & 1,000 & 277 \\

SuperGLUE & \texttt{CB} & Natural language inference
& Various & 3 & 250 & 56 \\

SuperGLUE & \texttt{WiC} & Word sense disambiguation
& Lexical resources & 2 & 1,000 & 638 \\

SuperGLUE & \texttt{COPA} & Commonsense reasoning
& Blogs and encyclopedia & 2 & 400 & 100 \\

SuperGLUE & \texttt{BoolQ} & Boolean question answering
& Wikipedia & 2 & 1,000 & 1,000 \\

SuperGLUE & \texttt{MultiRC} & Reading comprehension
& Various & 2 & 1,000 & 1,000 \\

Other & \texttt{IMDB} & Sentiment classification
& Movie reviews & 2 & 1,000 & 1,000 \\



\bottomrule
\end{tabular}
\caption{Datasets used in our continual learning
experiments. CL denotes the text-classification datasets used in the standard continual learning benchmark. Accuracy is used as the evaluation metric for all datasets.}
\label{tab:datasets}
\end{table*}

\FloatBarrier
\section{Experimental Settings}
\label{app:experimental-settings}

\begin{table*}[!t]
\centering
\footnotesize
\begin{tabular}{lll}
\toprule
\textbf{Setting} & \textbf{T5-Large} & \textbf{Llama Models} \\
\midrule

\multicolumn{3}{l}{\textit{Task-level training settings}} \\

Datasets (Orders 1--3)
& \texttt{DBPedia}, \texttt{Amazon}, \texttt{Yahoo}, \texttt{AGNews}
& \texttt{DBPedia}, \texttt{Amazon}, \texttt{Yahoo}, \texttt{AGNews} \\

Epochs per task
& $1$
& $1$ \\

Train samples
& $14{,}000$, $5{,}000$, $10{,}000$, $4{,}000$
& $14{,}000$, $5{,}000$, $10{,}000$, $4{,}000$ \\

Test samples
& $7{,}600$, $7{,}600$, $7{,}600$, $7{,}600$
& $7{,}600$, $7{,}600$, $7{,}600$, $7{,}600$ \\

Max source / target length
& $512$ / $50$
& $512$ / $50$ \\

\midrule
\multicolumn{3}{l}{\textit{Optimization settings}} \\

Per-device train batch size
& $32$
& $32$; $8$ (GORP) \\

Gradient accumulation
& $2$
& $2$; $8$ (GORP) \\

Effective batch size
& $64$
& $64$ \\

Precision
& bf16
& bf16 \\

Optimizer
& AdamW
& AdamW \\

LR scheduler / warmup
& constant / $0$
& constant / $0$ \\

Eval batch size
& $128$
& $32$ \\

\midrule
\multicolumn{3}{l}{\textit{Method-specific learning rates}} \\

SeqFT
& $1{\times}10^{-4}$
& $5{\times}10^{-6}$ \\

SeqLoRA
& $1{\times}10^{-4}$
& $1{\times}10^{-4}$ \\

TopoL*
& $1{\times}10^{-4}$
& $5{\times}10^{-6}$ \\

GORP (LoRA)
& $1{\times}10^{-3}$
& $2{\times}10^{-4}$\\

GORP (GaLore / EncDec)
& $1{\times}10^{-5}$ (O1--3); $1{\times}10^{-4}$ (O4--6)
& $1{\times}10^{-6}$ \\


N-LoRA
& $1{\times}10^{-4}$
& -- \\

Weight decay
& $0$
& $0$ \\

\midrule
\multicolumn{3}{l}{\textit{TopoLearner settings (TopoL*)}} \\

Freezing profile
& High-3 (dynamic projection split)
& High-3 (dynamic projection split) \\

Lowest-changing projections (fully frozen)
& $v, o$
& $k, v$ \\

Highest-changing projections (top-3 layers frozen)
& $q, k$
& $q, o$ \\

TopoL3 Moving Average $\alpha$
& $0.3$
& -- \\

TopoL4 Threshold $\tau$
& $0.005$
& -- \\

\midrule
\multicolumn{3}{l}{\textit{LoRA / adapter configuration}} \\

Rank / Alpha / Dropout
& $8/32/0.1$ 
& $8/32/0.1$ \\

\bottomrule
\end{tabular}
\caption{Training and evaluation settings for \texttt{T5-Large} (Orders 1--6) on both Standard CL Benchmark and Large Number of Tasks and \texttt{Llama-3.2-3B} continual-learning experiments (Orders 1--3) on Standard CL Benchmark. Dataset-specific training and evaluation sizes for Orders 4--6 are provided in Table~\ref{tab:datasets}.}
\label{tab:cl-hyperparameters}
\end{table*}


Table~\ref{tab:cl-hyperparameters} summarizes the complete training and evaluation configurations used for the \texttt{T5-Large} and \texttt{Llama-3.2-3B} experiments. It reports (a) task-level settings, including datasets, epochs per task, sample sizes, and sequence lengths; (b) optimization settings, including batch size, gradient accumulation, effective batch size, precision, optimizer, scheduler, and evaluation batch size; (c) method-specific learning rates and weight decay values for SeqFT, SeqLoRA, GORP, N-LoRA, and the \topol{1}--\topol{4} variants; and (d) the LoRA and \method configurations, including rank, scaling factor, dropout, freezing profiles, and adaptive hyperparameters. The table also distinguishes the configurations used for the encoder--decoder and decoder-only backbones, particularly where memory constraints require different per-device batch sizes or optimization settings. Unless otherwise specified, all hyperparameters are kept fixed across task orders and datasets within each benchmark to ensure consistent and reproducible comparisons.

For \texttt{T5-Large}, we fine-tune SeqFT, \topol{1}, and \topol{2} under five learning rates: \texttt{1e-3}, \texttt{3e-4}, \texttt{1e-4}, \texttt{3e-5}, and \texttt{1e-5}. Performance is most stable at \texttt{1e-4}; \texttt{1e-3} causes severe degradation, whereas \texttt{1e-5} underfits. Weight decay values of 0 and 0.01 yield no significantly different results, so we use a learning rate of \texttt{1e-4} and no weight decay in the main experiments. For GORP and N-LoRA, we use their published hyperparameter settings.


\FloatBarrier
\section{Large Language Model Results}
\label{app:large-llm-results}



\begin{table*}[!t]
\centering
\footnotesize
\setlength{\tabcolsep}{6pt}
\begin{tabular}{lccccccccccc}
\toprule
\multirow{2}{*}{\textbf{Method}}
& \multicolumn{4}{c}{\textbf{Std. CL Benchmark} $\uparrow$}
& \multicolumn{3}{c}{\textbf{Transfer} $\uparrow$}
& \multicolumn{2}{c}{\textbf{Time (min/order)} $\downarrow$}
& \multicolumn{2}{c}{\textbf{\%} $\downarrow$} \\
\cmidrule(lr){2-5}
\cmidrule(lr){6-8}
\cmidrule(lr){9-10}
\cmidrule(lr){11-12}
& \textbf{O1}
& \textbf{O2}
& \textbf{O3}
& \textbf{Avg.}
& \textbf{Learn.}
& \textbf{BWT}
& \textbf{FWT}
& \textbf{FT 1--3}
& \textbf{TDA}
& \textbf{Train.}
& \textbf{Upd.} \\
\midrule
\graycell{SeqFT}
& \graycell{72.2} & \graycell{\second{73.6}} & \graycell{73.0} & \graycell{73.0}
& \graycell{75.5} & \graycell{\second{$-$3.4}} & \graycell{\second{$+$7.5}}
& \graycell{11.3} & \graycell{N/A}
& \graycell{100.0} & \graycell{14.6} \\

SeqLoRA
& 69.1 & 70.9 & 72.5 & 70.8
& \second{76.3} & $-$7.3 & $+$5.5
& \second{10.0} & N/A
& \best{0.1} & 9.7 \\

GORP
& \second{73.2} & 73.4 & \second{73.7} & \second{73.4}
& \best{76.4} & $-$4.0 & $+$\best{28.4}
& 63.0 & N/A
& 22.0 & 9.7 \\
TopoL2
& \best{73.7} &\best{ 73.9} & \best{74.2 }& \best{73.9}
& 75.6 & $-$\best{2.2} & $+$5.9
&\best{ 9.7} & 2.2
& \second{14.7} & \best{2.6} \\
\bottomrule
\end{tabular}
\caption{\texttt{Llama-3.2-3B} continual-learning results (Order 1--3).
SeqFT/TopoL2: lr=$5{\times}10^{-6}$; SeqLoRA: lr=$10^{-4}$. The \best{best} and \second{second-best} results in each column are shown in blue and purple, respectively; ties receive the same formatting. Evaluation metrics in Appendix~\ref{app:cl-metrics}.}
\label{tab:large_llm_results}
\end{table*}






Following previous continual learning literature on large language models~\citep{wang2023orthogonal,du2024unlocking,wang2025continual}, we extend our evaluation beyond \texttt{T5-Large} by considering decoder-only Llama models. Rather than using the Llama-2 backbones adopted in most previous work, we evaluate \texttt{Llama-3.2-3B} to study whether \method generalizes to state-of-the-art open-source LLM under the same continual learning benchmark.

Table~\ref{tab:large_llm_results} summarizes the continual learning results on \texttt{Llama-3.2-3B} across the Standard CL Benchmark. We evaluate SeqFT, SeqLoRA, GORP, and \topol{2} under multiple learning rates to identify suitable optimization settings for each model while also reporting learning accuracy, backward and forward transfer, training time, TDA overhead, and the percentages of trainable and updated parameters.



\FloatBarrier
\section{Evaluation Metrics.}
\label{app:cl-metrics}

Let $R_{i,j}$ denote the test accuracy on task $j$ after training through task $i$, where $T$ is the total number of tasks. All metrics are computed separately for each task order and averaged across orders when an aggregate value is reported.

\paragraph{Learning Accuracy (Learn).}
Learning accuracy measures the model's performance on each task immediately after that task is learned:
\begin{equation}
\mathrm{Learn}
=
\frac{1}{T}
\sum_{j=1}^{T} R_{j,j}.
\end{equation}

\paragraph{Backward Transfer (BWT).}
BWT measures the effect of subsequent tasks on previously learned tasks:
\begin{equation}
\mathrm{BWT}
=
\frac{1}{T-1}
\sum_{j=1}^{T-1}
\left(
R_{T,j} - R_{j,j}
\right).
\end{equation}
Negative values indicate forgetting, whereas positive values indicate beneficial backward transfer.

\paragraph{Forward Transfer (FWT).}
FWT measures performance on a task before it is explicitly learned, relative to the pretrained model:
\begin{equation}
\mathrm{FWT}
=
\frac{1}{T-1}
\sum_{j=2}^{T}
\left(
R_{j-1,j} - b_j
\right),
\end{equation}
where $R_{j-1,j}$ is the accuracy on task $j$ immediately before training on it, and $b_j$ is the zero-shot accuracy of the pretrained model on task $j$.

\paragraph{Average Accuracy (ACC).}
The final average accuracy after completing the task sequence is
\begin{equation}
\mathrm{ACC}
=
\frac{1}{T}
\sum_{j=1}^{T} R_{T,j}.
\end{equation}

\paragraph{Trainable Percentage (Train. \%).}
Trainable percentage measures the fraction of model parameters that can receive gradients during training. Let $N$ denote the total number of model parameters and $N_{\mathrm{train}}$ denote the number of parameters with \texttt{requires\_grad=True}. We compute
\begin{equation}
\mathrm{Trainable}\%
=
100
\frac{N_{\mathrm{train}}}{N}.
\end{equation}
This metric describes the optimization scope of a method and is measured during the final task of each order.

\paragraph{Update Percentage (Upd.\%).}
Update percentage measures the fraction of floating-point weights in the final effective model that differ from the pretrained checkpoint. Let $N_{\mathrm{float}}$ denote the total number of floating-point weights and $U$ denote the number of weights whose absolute change exceeds $\epsilon$. We compute
\begin{equation}
\mathrm{Upd.}\%
=
100
\frac{U}{N_{\mathrm{float}}},
\end{equation}
where weight $k$ is counted as updated when
\begin{equation}
\left|
\theta_{T,k}-\theta_{0,k}
\right|
>
\epsilon,
\qquad
\epsilon=10^{-6}.
\end{equation}
Buffers and non-floating-point tensors are excluded. For LoRA-based methods, the adapter weights are merged into the pretrained model before Upd.\% is computed. Trainable\% and Upd.\% are therefore not interchangeable: the former measures which parameters can receive gradients, whereas the latter measures which effective model weights actually change.

\paragraph{TDA Time.}
TDA time includes the time required to compute the topological representations and construct the parameter-selection profiles:
\begin{equation}
\mathrm{Time}_{\mathrm{TDA}}
=
\sum_{i=1}^{T}
t_{\mathrm{TDA},i}.
\end{equation}
For methods that do not perform topological analysis, TDA time is N/A.




\FloatBarrier
\section{\topol{3} and \topol{4} Sensitivity}
\label{app:topol34-sensitivity}

\begin{table}[!ht]
\centering
\footnotesize
\setlength{\tabcolsep}{3pt}
\begin{tabular}{lcccccccc}
\toprule
& \multicolumn{4}{c}{\textbf{Std. CL Benchmark} $\uparrow$}
& \multicolumn{4}{c}{\textbf{Large \# of Tasks} $\uparrow$} \\
\cmidrule(lr){2-5}
\cmidrule(lr){6-9}
\textbf{Method}
& \textbf{O1} & \textbf{O2} & \textbf{O3} & \textbf{Avg.}
& \textbf{O4} & \textbf{O5} & \textbf{O6} & \textbf{Avg.} \\
\midrule
\multicolumn{9}{l}{\textit{TopoL3}} \\
$\alpha=0.3$
& \underline{80.0} & \underline{79.9} & \textbf{79.7} & \textbf{79.9}
& 70.8 & \underline{72.6} & \textbf{71.8} & \underline{71.7} \\


$\alpha=0.5$
& 79.9 & \underline{79.9} & \underline{79.6} & \underline{79.8}
& \textbf{73.4} & \textbf{73.2} & 33.0 & 59.9 \\

$\alpha=0.7$
& 79.9 & \textbf{80.0} & 79.5 & \underline{79.8}
& \underline{72.8} & 71.0 & 70.0 & 71.3 \\

$\alpha=0.9$
& \textbf{80.1} & 79.3 & 79.1 & 79.5
& 71.8 & 72.3 & \underline{71.7} & \textbf{71.9} \\

\midrule
\multicolumn{9}{l}{\textit{TopoL4}} \\
$\tau=0.001$
& \textbf{80.1} & \underline{80.5} & \textbf{79.6} & \textbf{80.1}
& 72.3 & 67.6 & \underline{68.5} & \underline{69.5} \\

$\tau=0.003$
& \underline{80.0} & \textbf{80.6} & \textbf{79.6} & \textbf{80.1}
& \textbf{73.0} & \underline{67.8} & 57.4 & 66.0 \\

$\tau=0.005$
& \underline{80.0} & \textbf{80.6} & \textbf{79.6} & \textbf{80.1}
& \underline{72.6} & 67.5 & \textbf{68.9} & \textbf{69.7} \\

$\tau=0.007$
& \underline{80.0} & \textbf{80.6} & \underline{79.0} & \underline{79.9}
& 72.5 & \textbf{68.5} & 59.6 & 66.8 \\

\bottomrule
\end{tabular}
\caption{Sensitivity of TopoL3 and TopoL4 to their method-specific hyperparameters. TopoL3 varies the moving average parameter $\alpha$, while TopoL4 varies the forgetting-triggered threshold $\tau$. The best and second-best results within each variant are shown in bold and underlined, respectively; ties receive the same formatting.}
\label{tab:topol34_sensitivity}
\end{table}

\topol{3} and \topol{4} introduce method-specific hyperparameters that control the topology profile update mechanism described in the methodology. Specifically, \topol{3} uses the averaged coefficient $\alpha$ to smooth profile updates, while \topol{4} uses the threshold $\tau$ to trigger profile recomputation.

As shown in Table~\ref{tab:topol34_sensitivity}, \topol{3} is stable for most values of $\alpha$, although $\alpha=0.5$ performs poorly on Order~6. For \topol{4}, $\tau=0.005$ achieves the strongest average performance on Orders~4--6. We therefore use $\alpha=0.3$ and $\tau=0.005$ in the main experiments.

\FloatBarrier
\section{Freezing Profile Sensitivity}
\label{app:freezing-profile}

\begin{table}[!ht]
\centering
\footnotesize
\setlength{\tabcolsep}{3.7pt}
\begin{tabular}{lcccccccc}
\toprule

\multirow{2}{*}{\textbf{Profile}}
& \multicolumn{4}{c}{\textbf{Std.\ CL Benchmark} $\uparrow$}
& \multicolumn{2}{c}{\textbf{Time (min/order)} $\downarrow$}
& \textbf{Upd.} $\downarrow$
\\
\cmidrule(lr){2-5}
\cmidrule(lr){6-7}
& \textbf{O1} & \textbf{O2} & \textbf{O3} & \textbf{Avg.}
& \textbf{FT} & \textbf{TDA} & \textbf{\%}
\\
\midrule
High-1  & 80.6 & 79.8 & 80.3 & 80.2 & 2.54 & 0.38 & 9.1 \\
High-2  & 80.3 & 80.6 & 80.2 & 80.3 & 2.54 & 0.40 & 9.0 \\
High-3  & 80.2 & 80.2 & 80.0 & 80.2 & 2.53 & 0.41 & 9.1 \\
High-4  & 80.3 & 80.3 & 79.9 & 80.2 & 2.54 & 0.41 & 9.0 \\
High-5  & 79.9 & 79.9 & 80.3 & 80.0 & 2.52 & 0.40 & 9.2 \\
High-6  & 80.1 & 79.8 & 79.8 & 79.9 & 2.52 & 0.40 & 9.0 \\
High-7  & 79.8 & 79.7 & 80.1 & 79.9 & 2.48 & 0.40 & 9.2 \\
High-8  & 77.3 & 80.0 & 80.2 & 79.2 & 2.48 & 0.41 & 9.0 \\
High-9  & 79.6 & 80.4 & 80.4 & 80.1 & 2.47 & 0.41 & 9.0 \\
High-10 & 79.7 & 79.8 & 79.2 & 79.6 & 2.46 & 0.41 & 9.0 \\
High-11 & 80.0 & 79.5 & 79.5 & 79.7 & 2.44 & 0.40 & 9.1 \\
High-12 & 79.5 & 77.9 & 78.4 & 78.6 & 2.44 & 0.41 & 9.0 \\
High-13 & 77.4 & 77.1 & 78.0 & 77.5 & 2.42 & 0.41 & 8.7 \\
High-14 & 75.0 & 77.1 & 77.9 & 76.7 & 2.41 & 0.41 & 8.6 \\
High-15 & 73.8 & 76.7 & 72.9 & 74.5 & 2.41 & 0.40 & 8.1 \\
High-16 & 74.2 & 75.1 & 72.5 & 73.9 & 2.41 & 0.40 & 7.6 \\
High-17 & 73.9 & 72.2 & 74.9 & 73.7 & 2.34 & 0.40 & 7.0 \\
High-18 & 71.8 & 71.8 & 73.2 & 72.3 & 2.34 & 0.40 & 6.1 \\
High-19 & 71.4 & 69.3 & 70.5 & 70.4 & 2.24 & 0.39 & 5.3 \\
High-20 & 72.7 & 72.0 & 71.3 & 72.0 & 2.17 & 0.39 & 4.5 \\
High-21 & 69.0 & 68.4 & 68.8 & 68.8 & 2.18 & 0.40 & 3.7 \\
High-22 & 67.8 & 65.4 & 65.9 & 66.4 & 2.17 & 0.40 & 2.6 \\
High-23 & 58.9 & 59.6 & 56.1 & 58.2 & 2.11 & 0.40 & 1.4 \\
High-24 & \textemdash & \textemdash & \textemdash & \textemdash & \textemdash & \textemdash & \textemdash \\
\bottomrule
\end{tabular}
\caption{Sensitivity of TopoL2 to different freezing profiles (High-1 to High-24). Results are averaged over task orders 1--3. Upd.\ \% is the fraction of full-model float weights changed vs.\ initial T5-large ($|\theta_{\mathrm{final}}-\theta_{\mathrm{initial}}|>10^{-6}$). High-24 leaves no trainable parameters for subsequent task adaptation and is therefore excluded from the accuracy comparison. Averages are computed from unrounded results.}
\label{tab:freezing_profile_sensitivity}
\end{table}

We evaluate \topol{2} across freezing profiles ranging from High-1 to High-24, where High-$k$ freezes the top-$k$ ranked layers for each projection type. As shown in Table~\ref{tab:freezing_profile_sensitivity}, performance remains stable at approximately 80\% through High-11, indicating that a substantial subset of highly ranked layers can be frozen without noticeably degrading accuracy. Beyond this range, performance gradually declines as increasingly restrictive profiles reduce the model's available adaptation capacity. We therefore use High-3 in the main experiments, as it preserves strong predictive performance while substantially limiting the number of parameters updated during continual learning.


\FloatBarrier
\section{Topological Drift Visualizations}
\label{app:topological-drift-plots}

\begin{definition}[Normalized task-relative topological drift]
\label{def:task_topological_drift}
For a projection $i\in\mathcal{I}$ and task position $r\in\{1,\ldots,T\}$, let
$D_i^{[r]}:=\widehat{\operatorname{SW}}_M\!\left(\operatorname{PD}_0(X_i^{[r-1]}),\operatorname{PD}_0(X_i^{[r]})\right)$
denote the topological change in projection $i$ induced by learning task $\mathcal{D}_{o_r}$. Since $X_i^{[0]}$ is the pretrained state, $D_i^{[1]}$ measures the change from the pretrained model after learning the first task.

For $r\geq 2$, we define the normalized task-relative topological drift as
$\Delta_i^{[r]}:=\frac{D_i^{[r]}}{\max\{D_i^{[1]},\epsilon_0\}}$,
where $\epsilon_0>0$ is a fixed numerical constant.
\end{definition}

The quantity $D_i^{[r]}$ measures only the change caused by task $\mathcal{D}_{o_r}$ because it compares the model immediately before and after that task. The denominator places subsequent task-induced changes on the scale established by the first task. The raw scores $D_i^{[r]}$ are used to rank projections, while $\Delta_i^{[r]}$ is used to compare the relative magnitude of structural change across task positions.

The following visualizations report topological task drift for Orders 1--3 and the K, Q, V, and O projection matrices. Unless otherwise stated, rows represent task orders and columns represent encoder self-attention, decoder self-attention, and encoder--decoder cross-attention.

The stacked segments represent the transitions $D_1 \rightarrow D_2$, $D_2 \rightarrow D_3$, and $D_3 \rightarrow D_4$. Results are shown in Figures~\ref{fig:topological-drift-bar-k}--\ref{fig:topological-drift-bar-o}.

\paragraph{Topological Distances.}
The curves show the layer-wise distances at each  checkpoint, where $l$, $p$, and $t$ denote the layer, projection matrix, and training stage, respectively. Results are shown in Figures~\ref{fig:topodrift-k}--\ref{fig:topodrift-o}.


\paragraph{Layer--Checkpoint Heatmaps.}
The heatmaps compare drift across layers and checkpoints for SeqFT and \topol{2} using a shared color scale. Frozen \topol{2} layers are shown in gray. Since V and O projections are frozen, only K and Q projections are included. Results are shown in Figures~\ref{fig:heatmap-o1-k}--\ref{fig:heatmap-o3-q}.

\appendixplot
{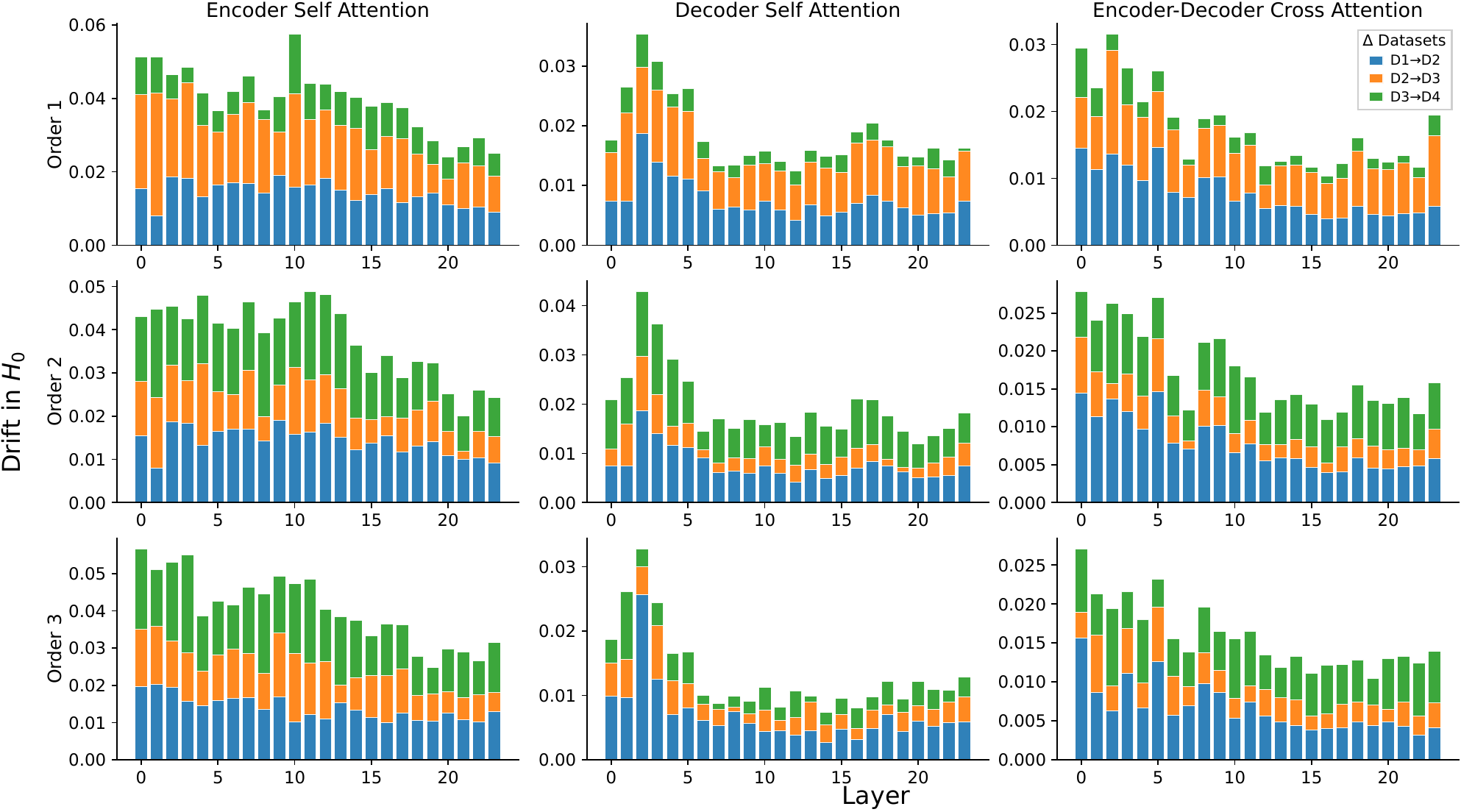}
{Incremental $H_0$ topological drift for the \textbf{K projection matrices} during SeqFT of \texttt{T5-Large} on Orders 1--3 of the Standard CL Benchmark. Rows represent task orders, columns represent attention modules, the x-axis denotes model layers, and the y-axis reports incremental $H_0$ topological drift. The stacked segments show the transitions $D_1\!\rightarrow\!D_2$, $D_2\!\rightarrow\!D_3$, and $D_3\!\rightarrow\!D_4$.}
{fig:topological-drift-bar-k}

\appendixplot
{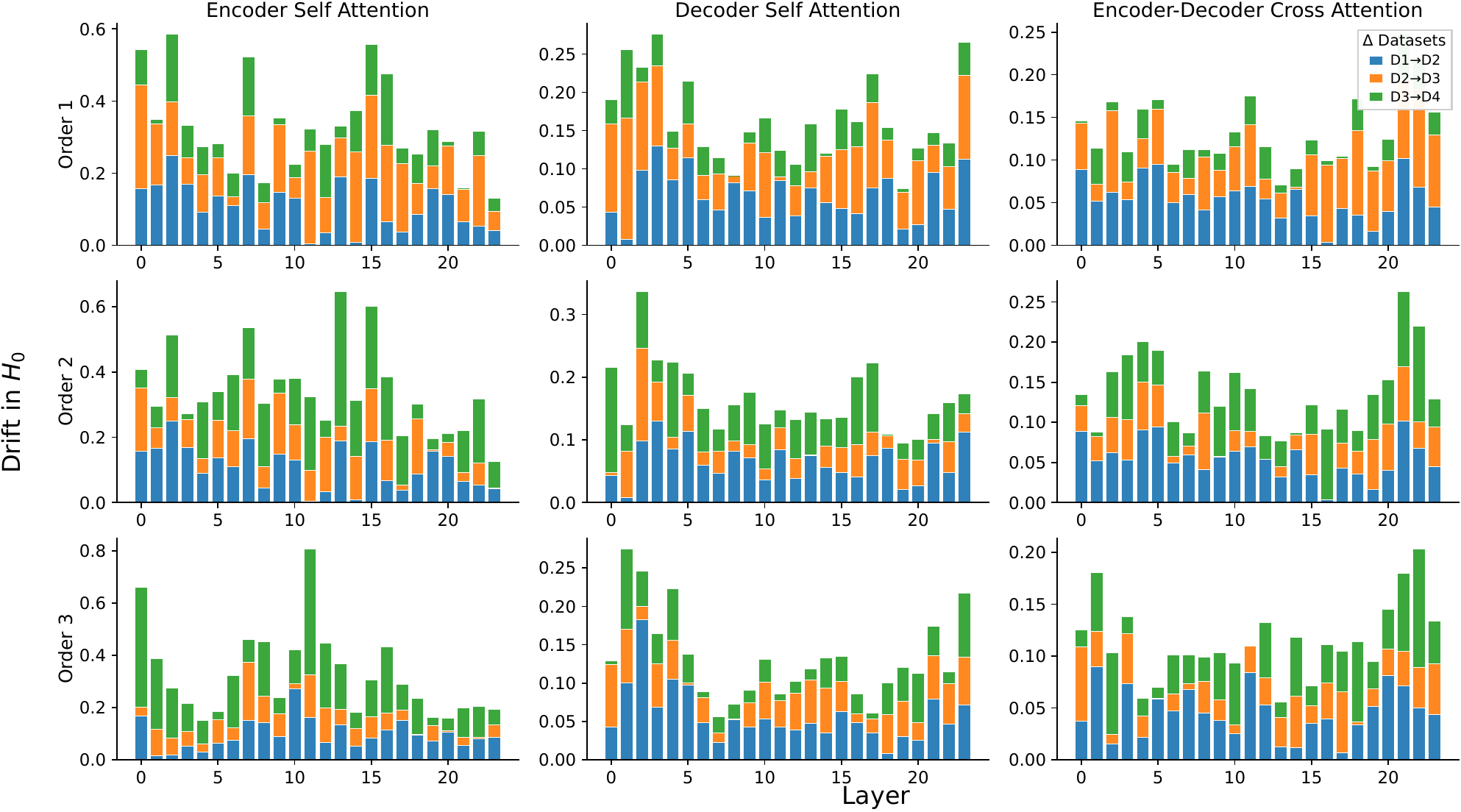}
{Incremental $H_0$ topological drift for the \textbf{Q projection matrices} during SeqFT of \texttt{T5-Large} on Orders 1--3 of the Standard CL Benchmark. Rows represent task orders, columns represent attention modules, the x-axis denotes model layers, and the y-axis reports incremental $H_0$ topological drift. The stacked segments show the transitions $D_1\!\rightarrow\!D_2$, $D_2\!\rightarrow\!D_3$, and $D_3\!\rightarrow\!D_4$.}
{fig:topological-drift-bar-q}

\appendixplot
{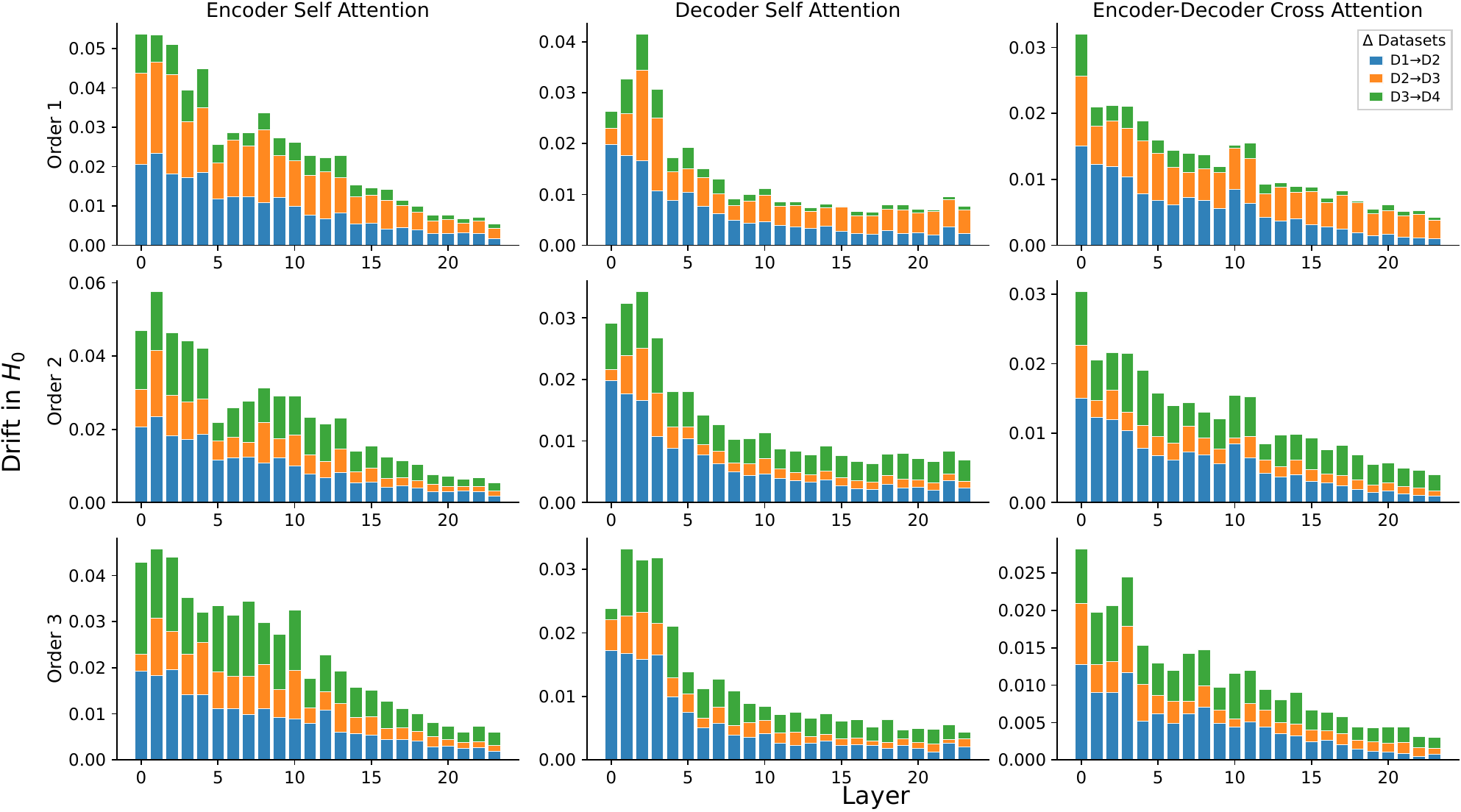}
{Incremental $H_0$ topological drift for the \textbf{V projection matrices} during SeqFT of \texttt{T5-Large} on Orders 1--3 of the Standard CL Benchmark. Rows represent task orders, columns represent attention modules, the x-axis denotes model layers, and the y-axis reports incremental $H_0$ topological drift. The stacked segments show the transitions $D_1\!\rightarrow\!D_2$, $D_2\!\rightarrow\!D_3$, and $D_3\!\rightarrow\!D_4$.}
{fig:topological-drift-bar-v}

\appendixplot
{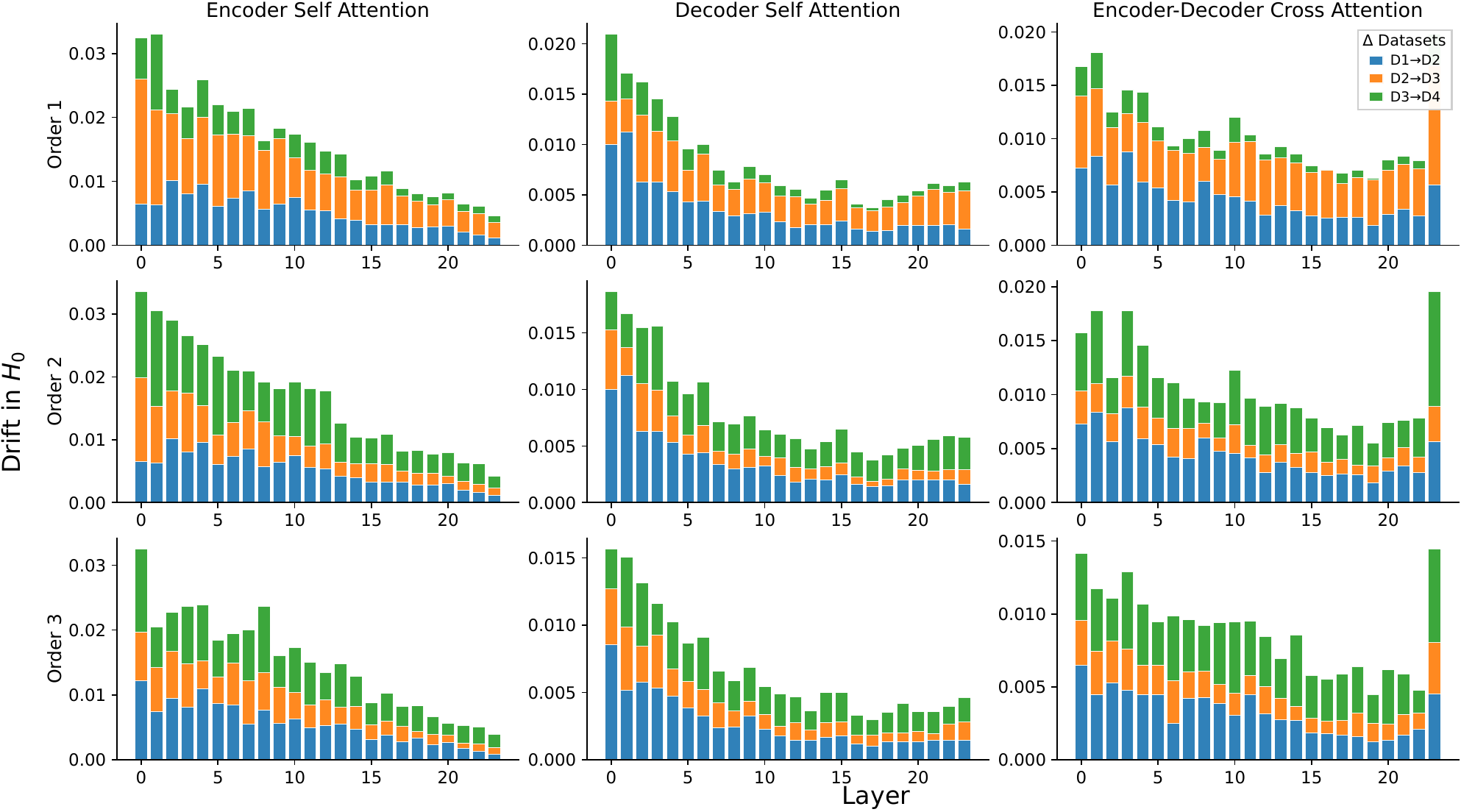}
{Incremental $H_0$ topological drift for the \textbf{O projection matrices} during SeqFT of \texttt{T5-Large} on Orders 1--3 of the Standard CL Benchmark. Rows represent task orders, columns represent attention modules, the x-axis denotes model layers, and the y-axis reports incremental $H_0$ topological drift. The stacked segments show the transitions $D_1\!\rightarrow\!D_2$, $D_2\!\rightarrow\!D_3$, and $D_3\!\rightarrow\!D_4$.}
{fig:topological-drift-bar-o}


\appendixplot
{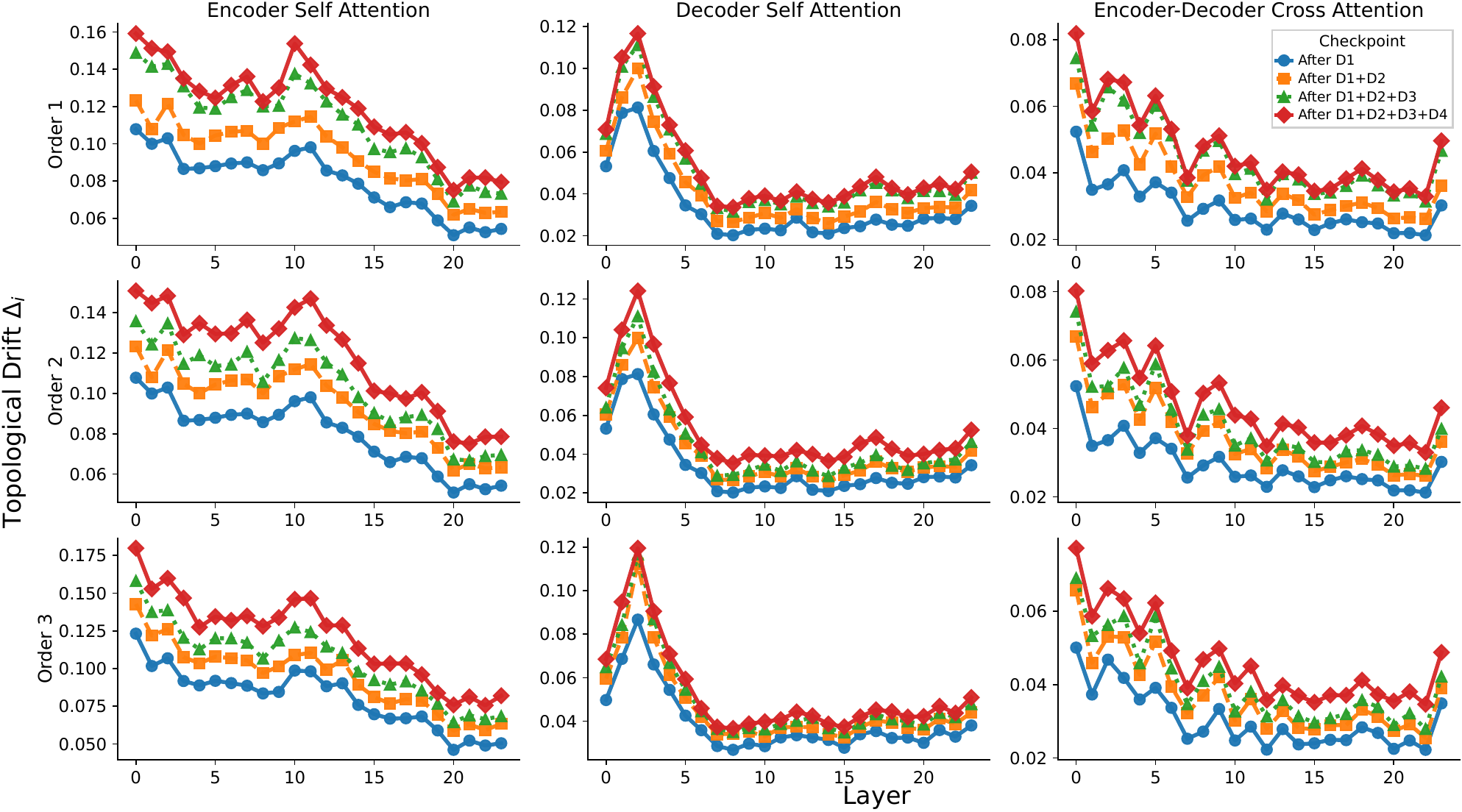}
{Layer-wise cumulative $H_0$ topological distances for the \textbf{K projection matrices} during SeqFT of \texttt{T5-Large} on Orders 1--3 of the Standard CL Benchmark. Rows represent task orders, columns represent attention modules, the x-axis denotes model layers, and the y-axis reports cumulative $H_0$ distance. The curves correspond to the checkpoints after $D_1$, $D_1{+}D_2$, $D_1{+}D_2{+}D_3$, and $D_1{+}D_2{+}D_3{+}D_4$.}
{fig:topodrift-k}

\appendixplot
{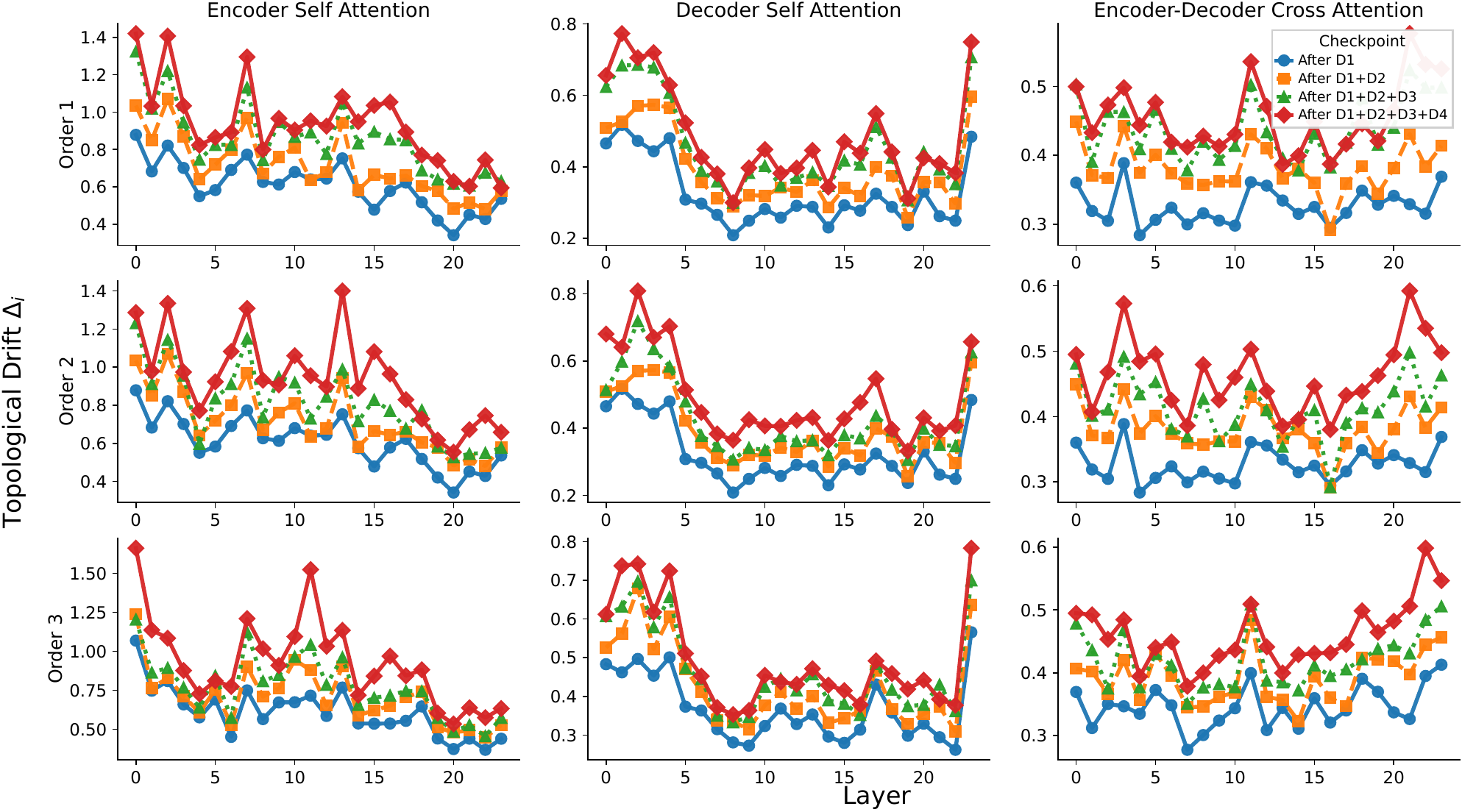}
{Layer-wise cumulative $H_0$ topological distance for the \textbf{Q projection matrices} during SeqFT of \texttt{T5-Large} on Orders 1--3 of the Standard CL Benchmark. Rows represent task orders, columns represent attention modules, the x-axis denotes model layers, and the y-axis reports cumulative $H_0$ distance. The curves correspond to the checkpoints after $D_1$, $D_1{+}D_2$, $D_1{+}D_2{+}D_3$, and $D_1{+}D_2{+}D_3{+}D_4$.}
{fig:topodrift-q}

\appendixplot
{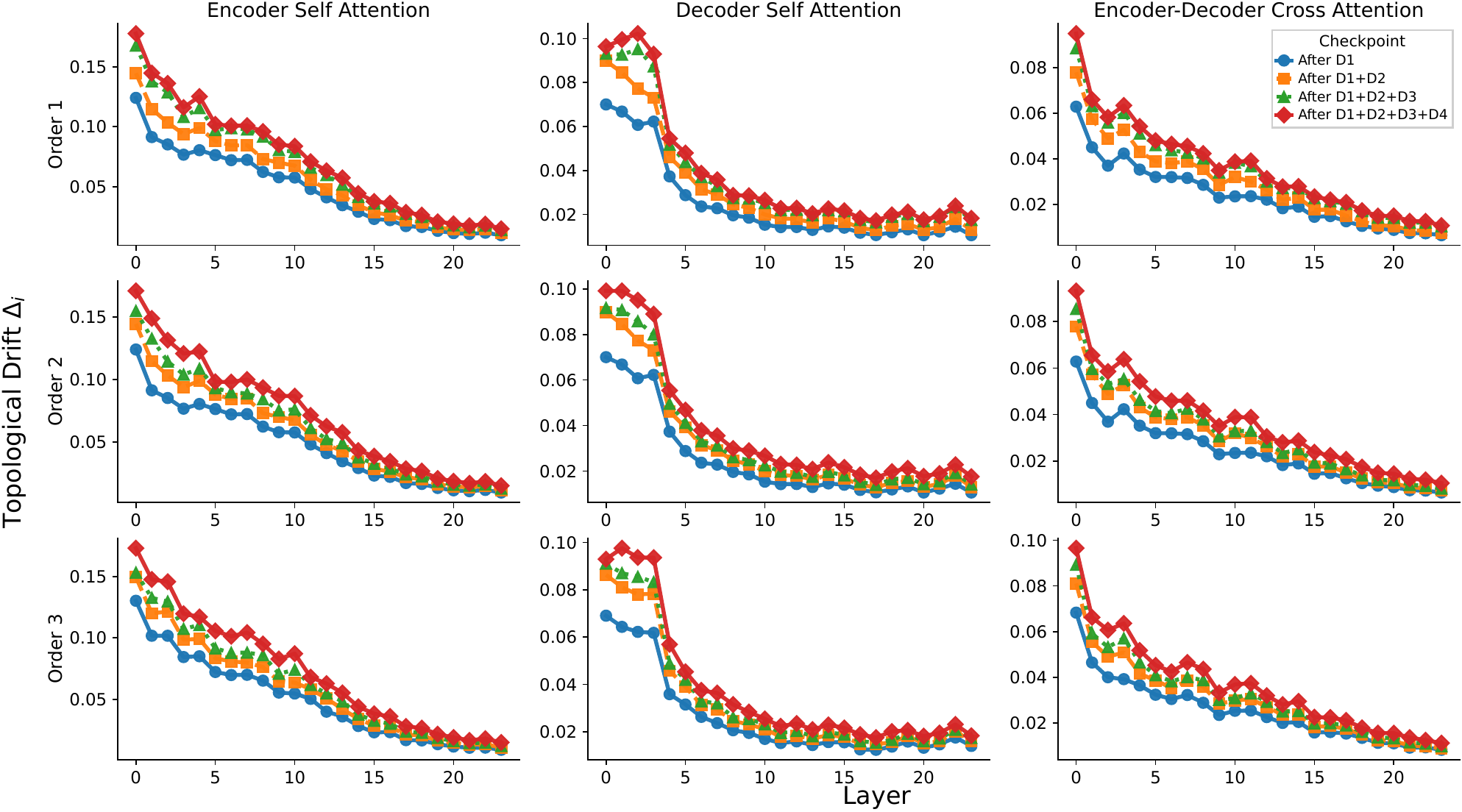}
{Layer-wise cumulative $H_0$ topological distance for the \textbf{V projection matrices} during SeqFT of \texttt{T5-Large} on Orders 1--3 of the Standard CL Benchmark. Rows represent task orders, columns represent attention modules, the x-axis denotes model layers, and the y-axis reports cumulative $H_0$ distance. The curves correspond to the checkpoints after $D_1$, $D_1{+}D_2$, $D_1{+}D_2{+}D_3$, and $D_1{+}D_2{+}D_3{+}D_4$.}
{fig:topodrift-v}

\appendixplot
{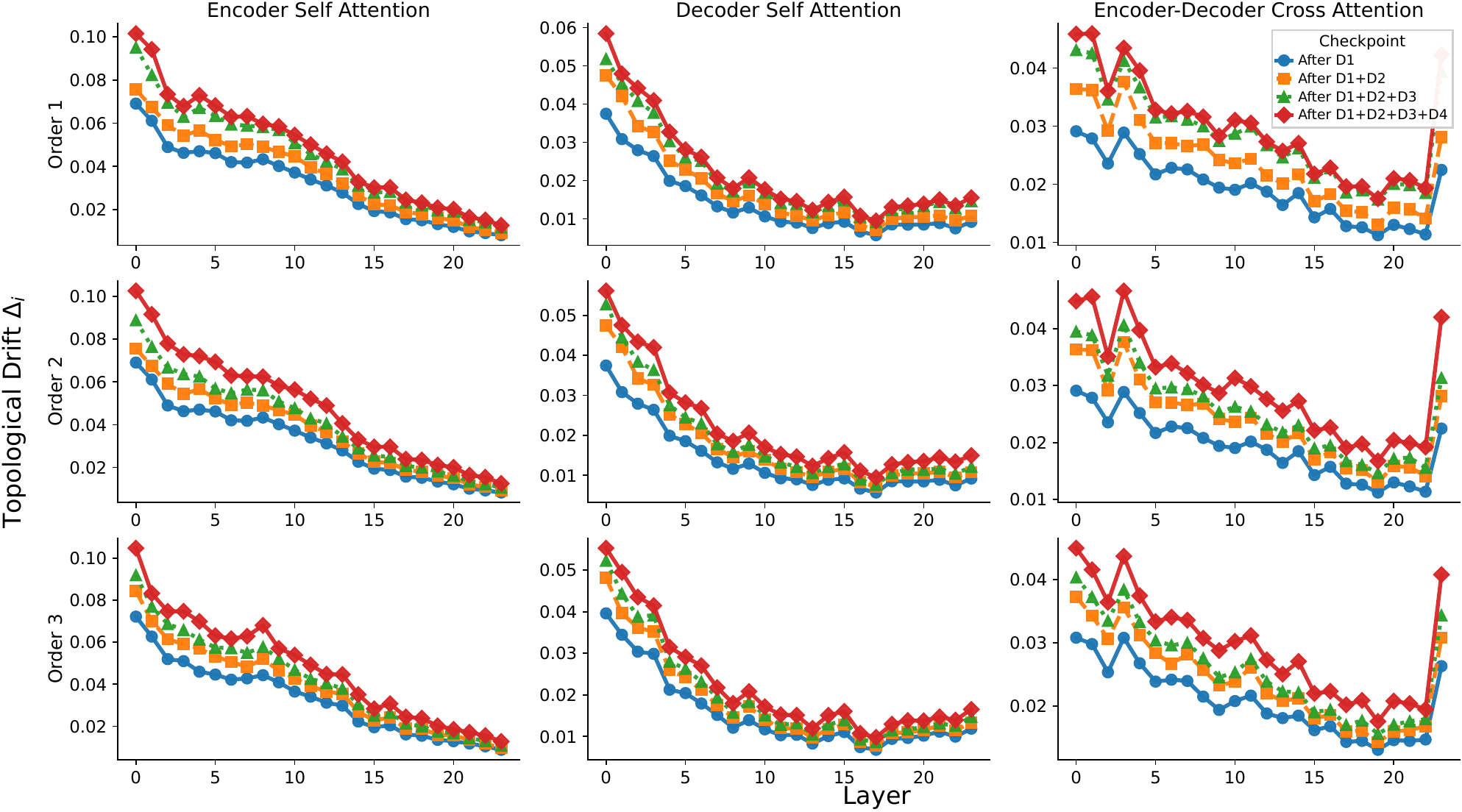}
{Layer-wise cumulative $H_0$ topological distance for the \textbf{O projection matrices} during SeqFT of \texttt{T5-Large} on Orders 1--3 of the Standard CL Benchmark. Rows represent task orders, columns represent attention modules, the x-axis denotes model layers, and the y-axis reports cumulative $H_0$ distance. The curves correspond to the checkpoints after $D_1$, $D_1{+}D_2$, $D_1{+}D_2{+}D_3$, and $D_1{+}D_2{+}D_3{+}D_4$.}
{fig:topodrift-o}

\appendixplot
{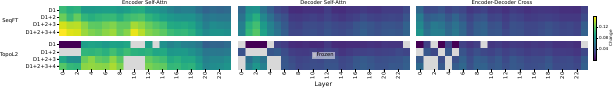}
{Layer--checkpoint cumulative $H_0$ topological drift for the \textbf{K projection matrices} of \texttt{T5-Large} on \textbf{Order 1} of the Standard CL Benchmark. The upper and lower heatmaps show SeqFT and TopoL2, respectively. The x-axis represents model layers, the y-axis represents cumulative training checkpoints, and cell color indicates cumulative drift from the pretrained model. Gray cells denote layers frozen by TopoL2.}
{fig:heatmap-o1-k}

\appendixplot
{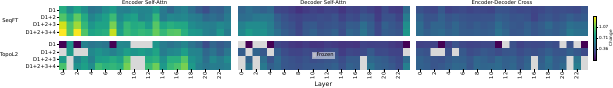}
{Layer--checkpoint cumulative $H_0$ topological drift for the \textbf{Q projection matrices} of \texttt{T5-Large} on \textbf{Order 1} of the Standard CL Benchmark. The upper and lower heatmaps show SeqFT and TopoL2, respectively. The x-axis represents model layers, the y-axis represents cumulative training checkpoints, and cell color indicates cumulative drift from the pretrained model. Gray cells denote layers frozen by TopoL2.}
{fig:heatmap-o1-q}




\appendixplot
{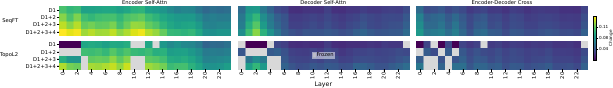}
{Layer--checkpoint cumulative $H_0$ topological drift for the \textbf{K projection matrices} of \texttt{T5-Large} on \textbf{Order 2} of the Standard CL Benchmark. The upper and lower heatmaps show SeqFT and TopoL2, respectively. The x-axis represents model layers, the y-axis represents cumulative training checkpoints, and cell color indicates cumulative drift from the pretrained model. Gray cells denote layers frozen by TopoL2.}
{fig:heatmap-o2-k}

\appendixplot
{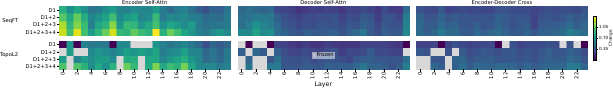}
{Layer--checkpoint cumulative $H_0$ topological drift for the \textbf{Q projection matrices} of \texttt{T5-Large} on \textbf{Order 2} of the Standard CL Benchmark. The upper and lower heatmaps show SeqFT and TopoL2, respectively. The x-axis represents model layers, the y-axis represents cumulative training checkpoints, and cell color indicates cumulative drift from the pretrained model. Gray cells denote layers frozen by TopoL2.}
{fig:heatmap-o2-q}




\appendixplot
{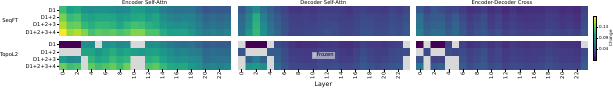}
{Layer--checkpoint cumulative $H_0$ topological drift for the \textbf{K projection matrices} of \texttt{T5-Large} on \textbf{Order 3} of the Standard CL Benchmark. The upper and lower heatmaps show SeqFT and TopoL2, respectively. The x-axis represents model layers, the y-axis represents cumulative training checkpoints, and cell color indicates cumulative drift from the pretrained model. Gray cells denote layers frozen by TopoL2.}
{fig:heatmap-o3-k}

\appendixplot
{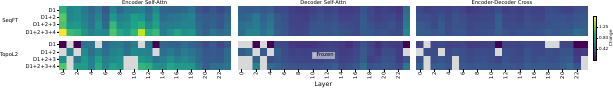}
{Layer--checkpoint cumulative $H_0$ topological drift for the \textbf{Q projection matrices} of \texttt{T5-Large} on \textbf{Order 3} of the Standard CL Benchmark. The upper and lower heatmaps show SeqFT and TopoL2, respectively. The x-axis represents model layers, the y-axis represents cumulative training checkpoints, and cell color indicates cumulative drift from the pretrained model. Gray cells denote layers frozen by TopoL2.}
{fig:heatmap-o3-q}



\end{document}